%% file: arxiv-draft.tex
\documentclass{article}
\PassOptionsToPackage{numbers, compress}{natbib}
\usepackage[pagebackref=true,colorlinks,citecolor=brown]{hyperref}
\usepackage{hyphenat}
\usepackage[main, final]{neurips_2026}

\usepackage[utf8]{inputenc} %
\usepackage[T1]{fontenc}    %
\usepackage{hyperref}       %
\usepackage{url}            %
\usepackage{booktabs}       %
\usepackage{amsfonts}       %
\usepackage{nicefrac}       %
\usepackage{microtype}      %
\usepackage{xcolor}         %
\usepackage{graphicx}
\usepackage{float}
\usepackage{amsmath}
\usepackage{amssymb}
\usepackage{mathtools}
\usepackage{amsthm} 
\usepackage{wrapfig}
\usepackage{caption}
\usepackage{algorithm}
\usepackage{algorithmic}
\usepackage{multirow}
\usepackage{subcaption}
\renewcommand{\paragraph}[1]{\vspace{.1em}\noindent\textbf{#1}}

\DeclareMathOperator*{\argmin}{argmin}

\title{Unifying Reasoning and Planning \\ through Energy Minimization}

\author{
  Adrian Rodriguez$^{1}$ \quad
  Angelica Kim$^{2}$ \quad
  Yunhui Guo$^{1}$ \quad
  Yilun Du$^{2}$ \\[0.1cm]
  \textnormal{$^{1}$\,The University of Texas at Dallas
  \qquad $^{2}$\,Harvard University} \\[0.1cm]
  \href{https://energy-based-model.github.io/ems/}
       {\texttt{energy-based-model.github.io/ems/}}
}

\begin{document}
\maketitle

\begin{abstract}
Neural networks often struggle to solve reasoning and planning problems more complex than those encountered during training. Energy-based models offer a natural approach to this challenge by learning objectives that can be optimized with additional computation. However, existing methods rely on specialized training and inference procedures, from differentiating through iterative optimization to annealing across noise-dependent energy landscapes. We introduce \emph{Energy Minimization Search} (EMS), a unified framework for reasoning and planning through a shared training objective and time-invariant energy minimization. EMS combines Equilibrium Matching with optional contrastive supervision to learn an energy function for each task, using the energy values to evaluate candidates and energy gradients to guide refinement. At inference time, we search on this fixed landscape, allocating additional computation to more refinement steps or candidate solutions. Across reasoning and planning tasks, EMS achieves competitive solution quality, with substantially fewer function evaluations and 33--40\% fewer parameters than diffusion-based EBM baselines on the four reasoning tasks.
\end{abstract}

\input{sections/introduction}
\input{sections/related-work}
\input{sections/energy-minimization-search.tex}
\input{sections/experiments}
\input{sections/limitations-and-conclusion}

\begin{ack}
    This work has been made possible in part by a gift from the Chan Zuckerberg Initiative Foundation to establish the Kempner Institute for the Study of Natural and Artificial Intelligence at Harvard University. This work was also supported by a research grant from Lambda, Inc., which provided computational resources.
\end{ack}

\bibliographystyle{plainnat}
\bibliography{references}
\newpage
\appendix
\input{sections/appendix.tex}
\end{document}

%% file: sections/introduction.tex
\section{Introduction}
\label{sec:introduction}
A central goal of artificial intelligence is to build systems that solve problems they have never seen before \cite{bottou-reasoning}, including reasoning problems with more constraints and planning problems with longer horizons than those encountered during training. Reasoning is often framed as constraint satisfaction over discrete assignments \cite{constraint}, while planning involves trajectories or sequential decisions \cite{planning}. Despite differences in their representations and models, both admit a common search structure: proposing candidate solutions, evaluating their compatibility with problem conditions, and refining them \cite{russell-ai}. This shared structure motivates learning objectives that guide search across both domains.

Energy-based models (EBMs) \cite{lecun-ebm,du-ebms,hinton-cd} provide a natural mechanism for this view. An EBM is trained to assign lower energy to valid solutions than to incompatible candidates, providing a learned compatibility score. Gradients of the same energy function can then refine candidate solutions toward lower energy, turning solution generation into optimization-based search. When a problem decomposes into local constraints, their energies can be summed to guide search over the complete solution \cite{oarga-ebm}. Thus, both domains admit optimization in a learned energy landscape.

Prior work applies energy-based modeling to reasoning \citep{du-irem,du-ired,oarga-ebm} and planning \citep{gkanatsios-planning,du-planning,chen-ebmplanning}, using different parameterizations, training objectives, and search procedures. Recent diffusion-based EBMs learn time-dependent landscapes conditioned on noise level. Inference traverses these landscapes according to a noise schedule, sometimes performing multiple refinement updates within each landscape \citep{du-ired,oarga-ebm}. Although annealing can facilitate search, it requires coordinating refinement across changing objectives. This raises the question of whether a shared training objective can support effective reasoning and planning by learning energy functions that remain fixed throughout search. 

\begin{figure}[t]
    \centering
    \includegraphics[width=0.80\linewidth]{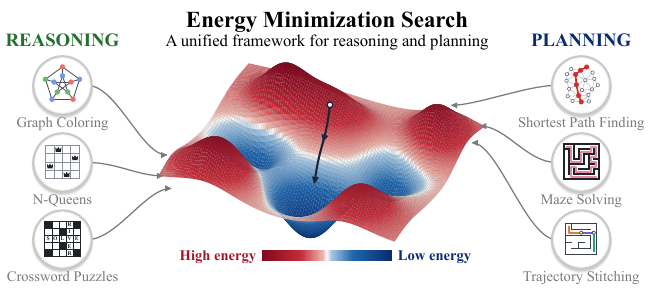}
    \caption{\textbf{Unifying reasoning and planning through energy minimization.}
    EMS combines Equilibrium Matching and contrastive supervision to
    learn a time-independent energy function for each task, then refines
    candidate assignments or trajectories through gradient-based search towards valid solutions at low energy.}
    \label{fig:intro}
    \vspace{-15pt}
\end{figure}

We introduce \emph{Energy Minimization Search} (EMS), a unified framework for reasoning and planning through time-invariant energy minimization (Figure~\ref{fig:intro}). EMS combines Equilibrium Matching \cite{wang-eqm} with optional contrastive supervision. Equilibrium Matching supervises gradients that guide invalid candidates toward valid solutions, while contrastive supervision encourages valid solutions to have lower energy than incompatible alternatives. The same training objective and energy minimization formulation apply across both reasoning and planning. At inference time, EMS uses gradient-based search to refine candidates on a fixed energy landscape. Additional search methods can be used and computation can be allocated to more refinement steps or more candidates during inference.

Our contributions are threefold. First, we present EMS as a shared framework for reasoning and planning through a common training objective and time-independent energy minimization. Second, we evaluate it on graph coloring, N-Queens, 3-SAT, crosswords, path finding, and maze navigation, finding competitive or improved solution quality relative to the evaluated baselines, with fewer parameters in the reported model comparisons and substantially fewer function evaluations than the evaluated diffusion-based EBMs on all four reasoning tasks. Third, we analyze the effects of contrastive supervision, search methods, and inference budgets, and characterize the remaining limitations of long-horizon trajectory stitching.

%% file: sections/related-work.tex
\section{Related Work}
\label{sec:related-works}
\paragraph{Diffusion for Reasoning and Planning.}
Diffusion models \citep{ho-ddpm,sohldickstein-diffusion} generate candidates through iterative denoising, with applications to reasoning \citep{du-ired,mgdm}, trajectory planning \citep{janner-planning,ajay-generative}, motion and task planning \citep{carvalho-diffusion,luo-planning,yang-planning,fang-diffusion}, and hierarchical planning \citep{hdmi,chen-planning-diffusion}. CompDiffuser stitches short trajectories through diffusion composition \citep{luo-stitching}, while Energy-based Compositional Diffusion Planning constructs a global energy from local denoiser potentials and boundary interactions \citep{sun-planning}. These approaches use noise-conditioned denoising or energy refinement during inference. EMS instead applies time-independent energy minimization to both reasoning and planning.

\paragraph{Reasoning as Optimization and Iterative Computation.} Neural reasoning systems incorporate structured computation through differentiable satisfiability solvers \citep{wang-satnet}, theorem proving \citep{rocktäschel-proving,minervini-reasoning}, probabilistic logic \citep{manhaeve-probabilistic-logic}, and optimization layers \citep{amos-optnet,thayaparan-programming}. Other approaches use neural programs \citep{graves-turing,reed-interpreters,kaiser-neural}, adaptive computation \citep{graves-recurrent,banino-ponder}, or recurrent refinement \citep{wang-hrm,jolicoeurmartineau-trm,baek-recursive,helbling-reasoning}. EMS expresses refinement through gradients of a learned scalar energy, with the search method and inference budget chosen separately from the trained model.

\paragraph{Reasoning and Planning as Energy Minimization.}
EBMs provide learned objectives for reasoning \citep{du-irem,gladstone-ebt} and planning \citep{du-planning,gkanatsios-planning,chen-ebmplanning}. IREM and EBT differentiate through iterative solution updates, while IRED uses diffusion-based gradient and energy supervision \citep{du-ired}. Compositional energy-based reasoning sums learned constraint energies at inference \citep{oarga-ebm}, and CCEM trains input-convex energies with an unrolled projected solver \citep{roketlishvili-ccem}. Time-independent energy learning \cite{song-ebm} predates EMS, including contrastive divergence \citep{hinton-cd}, score matching \citep{hyvarinen-sm,song-ssm}, and Energy Matching \citep{balcerak-em,balcerak-gem}. EMS adopts the explicit energy formulation of Equilibrium Matching \citep{wang-eqm}, adding contrastive supervision for conditional reasoning and planning without an inner solution refinement loop during training.

%% file: sections/energy-minimization-search.tex
\section{Energy Minimization Search}
\label{sec:ems}

\subsection{A Unified Energy Formulation}
\label{method:unified}

\begin{figure}[t]
    \centering
    \includegraphics[width=\linewidth]{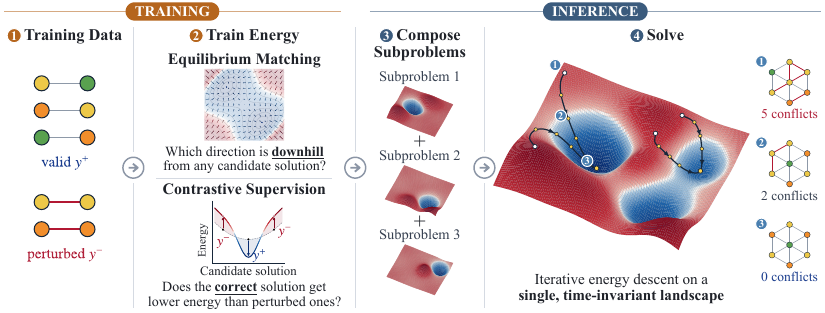}
    \caption{\textbf{Overview of Energy Minimization Search (EMS)}.
    \textbf{(1)} Training data pair valid solutions $y^{+}$ with
    perturbed negatives $y^{-}$.
    \textbf{(2)} Equilibrium Matching and contrastive supervision train a
    single time-invariant energy $E_\theta$ whose negative gradients point toward
    valid solutions, which receive lower energy than perturbed ones.
    \textbf{(3)} At inference, optionally, subproblem energies are summed into one
    global objective. \textbf{(4)} Gradient-based search on this fixed landscape iteratively
    refines a candidate, here from 5 conflicts to a valid graph coloring.}
    \label{fig:method}
    \vspace{-10pt}
\end{figure}

We formulate reasoning and planning as optimization over a learned energy landscape. The energy function evaluates the compatibility of a candidate solution with the problem conditions, while its gradients guide iterative refinement. Figure~\ref{fig:method} provides an overview of the framework.

Let $\mathbf{x}$ denote the conditions of a problem instance, such as logical constraints or an environment with start and goal configurations, and let $\mathbf{y}$ denote a candidate assignment or trajectory. We train an energy function, parameterized by $\theta$,
$E_\theta:\mathbb{R}^{d_x}\times\mathbb{R}^{d_y}\rightarrow\mathbb{R}$
to assign lower energy to valid solutions than to incompatible
candidates \citep{lecun-ebm}. Inference then corresponds to minimizing this energy with respect to the candidate solution:
\begin{equation}
    \mathbf{y}^{*}\in\argmin_{\mathbf{y}}
    E_\theta(\mathbf{x},\mathbf{y}).
    \label{eq:energy-minimization}
\end{equation}
We approximate this minimization  using the gradient-based search methods
described in Section~\ref{subsec:unified}. For discrete tasks, we optimize continuous relaxations of candidate assignments and decode them into discrete solutions before evaluating metrics. Task encoding and decoding is described in Appendix~\ref{app:reasoning}.

EMS uses the same training objective and energy-minimization formulation for reasoning and planning. We train a separate model for each task and keep its energy landscape fixed throughout inference. The input and solution encodings follow the benchmarks, while architecture and search settings are adapted for time-invariant energies, staying as close as possible to the corresponding baselines. Appendix~\ref{app:energy-training} provides details on energy parameterization and training.

\subsection{Learning a Time-Invariant Energy Landscape}
\label{subsec:eqm}

We train an energy function to both evaluate candidate solutions and guide their refinement. This requires assigning lower energy to valid solutions while learning gradients that direct invalid candidates toward them. We address these two requirements jointly through Equilibrium Matching, which supervises refinement directions, and contrastive supervision, which distinguishes valid solutions from incompatible alternatives. Both objectives train the same energy function.

\paragraph{Equilibrium Matching.}
We use the explicit energy formulation of Equilibrium Matching (EqM) \citep{wang-eqm} to learn gradients that guide corrupted candidates toward valid solutions. For a training pair $(\mathbf{x},\mathbf{y})$, we sample Gaussian noise $\boldsymbol{\epsilon}\sim\mathcal{N}(\mathbf{0},\mathbf{I})$ and a coefficient $\gamma\sim\mathcal{U}(0,1)$, then construct a corrupted candidate:
\begin{equation}
    \mathbf{y}_{\gamma}
    =
    \gamma\mathbf{y}+(1-\gamma)\boldsymbol{\epsilon}.
    \label{eq:interpolation}
\end{equation}
We train the energy function by minimizing
\begin{equation}
    \mathcal{L}_{\mathrm{EqM}}
    =
    \mathbb{E}
    \left[
    \left\|
    \nabla_{\mathbf{y}_{\gamma}}
    E_\theta(\mathbf{x},\mathbf{y}_{\gamma})
    -
    \lambda(\boldsymbol{\epsilon}-\mathbf{y})c(\gamma)
    \right\|_2^2
    \right].
    \label{eq:eqm-loss}
\end{equation}
Here, $\lambda>0$ scales the target gradient. The target energy gradient
points from the clean solution toward noise, so moving along its negative
guides the corrupted candidate toward the solution. We set
$c(\gamma)=(1-\gamma)$ so that the target gradient vanishes as $\gamma$
approaches the clean solution endpoint. We use $\gamma$ to construct
the corrupted candidate and training target, but do not provide it to
the energy model. The learned energy landscape therefore remains fixed
throughout inference.

\paragraph{Contrastive Supervision.} EqM supervises refinement directions but does not explicitly encourage lower energy for valid solutions than for perturbed invalid candidates.
We therefore add contrastive supervision \citep{du-ired,oarga-ebm}.
For each clean solution $\mathbf{y}^{+}=\mathbf{y}$, we construct
negative candidates $\{\mathbf{y}^{-}_j\}_{j=1}^{J}$ directly using
task-specific perturbations or constraint violations. For example,
we perturb an N-Queens row by removing its queen or adding queens
at other positions.

We corrupt the positive and each negative using
Eq.~\eqref{eq:interpolation} with the same coefficient $\gamma$ and
noise $\boldsymbol{\epsilon}$, obtaining $\mathbf{y}_{\gamma}^{+}$
and $\{\mathbf{y}_{\gamma,j}^{-}\}_{j=1}^{J}$. We use the same
corrupted positive in both the EqM and contrastive objectives.
The contrastive loss encourages this positive to have lower energy
than the corresponding negatives:
\begin{equation}
    \mathcal{L}_{\mathrm{CL}}
    =
    \mathbb{E}
    \left[
    -\log
    \frac{
        \exp[-E_\theta(\mathbf{x},\mathbf{y}_{\gamma}^{+})]
    }{
        \exp[-E_\theta(\mathbf{x},\mathbf{y}_{\gamma}^{+})]
        +
        \sum_{j=1}^{J}
        \exp[-E_\theta(\mathbf{x},\mathbf{y}_{\gamma,j}^{-})]
    }
    \right].
    \label{eq:contrastive-loss}
\end{equation}
We combine the two objectives as
$\mathcal{L}=\mathcal{L}_{\mathrm{EqM}}+\beta\mathcal{L}_{\mathrm{CL}}$,
where $\beta\geq0$. Crosswords and PointMaze planning
use EqM alone ($\beta=0$). We select $\lambda$ and $\beta$ using validation
instances and report task-specific perturbations and settings in
Appendices~\ref{app:reasoning} and~\ref{app:planning}. Algorithm~\ref{alg:training} summarizes
training.

\begin{figure}[t]
    \centering
    \begin{minipage}[t]{0.48\linewidth}
        \begin{algorithm}[H]
            \caption{\small EMS Training Update}
            \label{alg:training}
            \small
            \begin{algorithmic}[1]
                \REQUIRE Data $\mathcal{D}$, energy $E_\theta$,
                $\lambda$, $\beta$, negative construction rule $\mathcal{P}$
                \STATE Sample $(\mathbf{x},\mathbf{y}^{+})\sim\mathcal{D}$
                \STATE Sample shared $\gamma\sim\mathcal{U}(0,1)$,
                $\boldsymbol{\epsilon}\sim\mathcal{N}(\mathbf{0},\mathbf{I})$
                \STATE Construct
                $\{\mathbf{y}^{-}_j\}\leftarrow
                \mathcal{P}(\mathbf{x},\mathbf{y}^{+})$
                \STATE Interpolate $\mathbf{y}^{+}$ and $\{\mathbf{y}^{-}_j\}$ using Eq.~\eqref{eq:interpolation}
                \STATE
                $\mathbf{g}\leftarrow
                \lambda(\boldsymbol{\epsilon}-\mathbf{y}^{+})(1-\gamma)$
                \STATE Compute $\mathcal{L}_{\mathrm{EqM}}$
                with $\nabla_{\mathbf{y}} E_\theta$
                and $\mathbf{g}$ using Eq.~\eqref{eq:eqm-loss}
                \STATE Compute $\mathcal{L}_{\mathrm{CL}}$ 
                using $E_\theta$ and Eq.~\eqref{eq:contrastive-loss}
                \STATE Update $\theta$ using
                $\nabla_\theta(\mathcal{L}_{\mathrm{EqM}}
                +\beta\mathcal{L}_{\mathrm{CL}})$
                \STATE \textbf{return} $\theta$
            \end{algorithmic}
        \end{algorithm}
    \end{minipage}
    \hfill
    \begin{minipage}[t]{0.48\linewidth}
        \begin{algorithm}[H]
            \caption{\small EMS Inference (Gradient Descent)}
            \label{alg:inference}
            \small
            \begin{algorithmic}[1]
                \REQUIRE Conditions $\mathbf{x}$, energy $E_\theta$,
                particles $P$, steps $K$, step size $\eta$
                \STATE Construct full-instance or composed
                $E_{\mathrm{search}}$
                \FOR{$p=1,\ldots,P$}
                    \STATE Initialize
                    $\mathbf{y}^{0}_p\sim\mathcal{N}(\mathbf{0},\mathbf{I})$
                    \FOR{$k=0,\ldots,K-1$}
                        \STATE
                        $\mathbf{y}^{k+1}_p\leftarrow
                        \mathbf{y}^{k}_p-\eta\nabla_{\mathbf{y}}
                        E_{\mathrm{search}}(\mathbf{x},\mathbf{y}^{k}_p)$
                    \ENDFOR
                \ENDFOR
                \STATE
                $p^{*}\leftarrow\argmin_p
                E_{\mathrm{search}}(\mathbf{x},\mathbf{y}^{K}_p)$
                \STATE \textbf{return}
                $\operatorname{Decode}(\mathbf{y}^{K}_{p^{*}})$
            \end{algorithmic}
        \end{algorithm}
    \end{minipage}
    \vspace{-10pt}
\end{figure}

\subsection{Composition and Search}
\label{subsec:unified}

An advantage of EBMs is that they separate the learned representation
of a problem from the procedure used to solve it. This allows us to
choose the inference algorithm and computational budget while keeping
the learned energy function fixed. In EMS, we first construct an energy
over the complete problem, either directly or by composing local
energies. We then search this landscape using different refinement
procedures, with additional computation allocated to more refinement
steps or candidate solutions at inference time.

\paragraph{Full-Instance and Compositional Energies.}
When trained on complete assignments or trajectories, EMS learns an
energy over the full solution, which we minimize directly at inference
time. With local training examples, such as colored edges or satisfied
clauses, we follow prior work \citep{oarga-ebm} and construct a global
energy compositionally by summing the local energies:
\begin{equation}
    E_{\mathrm{comp}}(\mathbf{x},\mathbf{y})
    =
    \sum_{i=1}^{N}
    E_\theta(\mathbf{x}_i,\mathbf{y}_i),
    \label{eq:composed-energy}
\end{equation}
where $\mathbf{x}_i$ describes local component $i$ and
$\mathbf{y}_i$ contains the corresponding variables from the global
candidate $\mathbf{y}$. A full-instance energy is the special case
$N=1$. Components can share variables, so each variable receives
gradient contributions from all local energies in which it appears.
Minimizing the sum therefore jointly refines assignments across
overlapping constraints.

Composition allows the same local model to be reused across problems
with different numbers and arrangements of constraints, provided the
local input representations remain compatible. For graph coloring,
a model trained on valid color assignments to pairs of adjacent nodes
can be applied to larger graphs by adding one energy term per edge. Both full-instance and compositional energies thus use the same learning objective and search formulation.

\paragraph{Search.}
We consider three search procedures on EMS, with different benefits for refinement and exploration. Each operates on the same fixed energy
landscape, starting from $P$ candidates searching in parallel and initialized independently
from Gaussian noise. For brevity, the updates below use $E_\theta$ as the global energy for full-instance and compositional energies.

\textit{Gradient Descent (GD).}
GD provides deterministic refinement by following the negative
energy gradient:
\begin{equation}
    \mathbf{y}^{k+1}
    =
    \mathbf{y}^{k}
    -
    \eta\nabla_{\mathbf{y}}
    E_\theta(\mathbf{x},\mathbf{y}^{k}),
    \label{eq:search-update}
\end{equation}
where $\eta>0$ is the step size and $k$ indexes refinement steps.

\textit{Unadjusted Langevin Algorithm (ULA).}
ULA adds independent Gaussian noise to each update, allowing
candidates to explore beyond deterministic descent trajectories and help escape poor local energiy minima:
\begin{equation}
    \mathbf{y}^{k+1}
    =
    \mathbf{y}^{k}
    -
    \eta\nabla_{\mathbf{y}}
    E_\theta(\mathbf{x},\mathbf{y}^{k})
    +
    \sqrt{2\eta}\,\boldsymbol{\xi}^{k},
    \qquad
    \boldsymbol{\xi}^{k}\sim
    \mathcal{N}(\mathbf{0},\mathbf{I}).
\end{equation}

\textit{Parallel Energy Minimization (PEM).}
PEM \citep{oarga-ebm} concentrates computation on candidates with
lower energy. At each iteration, we resample $P$ particles
$\{\mathbf{y}_p^{k}\}_{p=1}^{P}$ with replacement from an
energy-based distribution
$\operatorname{softmax}_p
(-E_\theta(\mathbf{x},\mathbf{y}_p^{k}))$.
We then refine the resampled particles $\widetilde{\mathbf{y}}_p^{k}$:
\begin{equation}
    \mathbf{y}_p^{k+1}
    =
    \widetilde{\mathbf{y}}_p^{k}
    +
    \sigma\boldsymbol{\xi}_p^{k}
    -
    \eta\nabla_{\mathbf{y}}
    E_\theta(\mathbf{x},\widetilde{\mathbf{y}}_p^{k}),
    \qquad
    \boldsymbol{\xi}_p^{k}\sim
    \mathcal{N}(\mathbf{0},\mathbf{I}),
\end{equation}
where $\sigma$ is the noise scale. Independent noise allows
duplicated particles to explore different refinement trajectories.

After refinement, we select the candidate with the lowest energy
and decode it into a solution. The search method, refinement steps,
and candidate count can all be changed without retraining the energy
function. Algorithm~\ref{alg:inference} summarizes GD inference.
Additional search variants and task-specific comparisons appear in
Appendix~\ref{app:search-methods} and
Appendices~\ref{app:reasoning}--\ref{app:planning}, respectively.

%% file: sections/experiments.tex
\section{Experiments}
\label{sec:experiments}

We evaluate EMS on four compositional reasoning tasks, shortest-path finding, continuous trajectory planning, and stitching short segments into longer plans. We compare solution quality, model size, and inference budgets, and examine the effects of contrastive supervision and search methods.

For diffusion comparisons, we follow the baselines' data, encoding, decoding, and evaluation protocols, retaining their backbones without time conditioning \citep{du-ired,oarga-ebm,ajay-generative,luo-stitching}. Removing time conditioning reduces parameter counts. Table~\ref{tab:inference-budget} in Appendix~\ref{app:inference-budget} reports these counts and model forward evaluations (NFE), including refinement and scoring, per candidate and in total. Task settings, baseline differences, and ablations appear in Appendices~\ref{app:reasoning} and~\ref{app:planning}.

\subsection{Reasoning}
\label{exp:reasoning}

\subsubsection{Graph Coloring}
\label{exp:graph-coloring}

\paragraph{Task and Setup.}
We first test whether energies learned from individual edges can guide search over an entire graph. Graph coloring assigns one of $k$ colors to each node so that adjacent nodes receive different colors. We use the graph's chromatic number as $k$ and measure the number of conflicting edges under the benchmark protocol of \citet{oarga-ebm}. EMS trains on valid colored edges and sums their energies over each test graph. We evaluate five graphs per distribution and compare against GCN \citep{kipf-graph}, GAT \citep{velickovic-graph}, XLVIN \citep{deac-xlvin}, GNN-GCP \citep{lemos-graph}, and DiffEBM \citep{oarga-ebm}. EMS uses ULA with 128 candidates and 500 updates, matching DiffEBM's candidate count.

\begin{table}[h]
    \centering
    \setlength{\tabcolsep}{3pt}
    \resizebox{\linewidth}{!}{
    \begin{tabular}{lcccccc}
        \toprule
        Distribution
        & GCN
        & GAT
        & XLVIN
        & GNN-GCP
        & DiffEBM
        & EMS \\
        \midrule
        Erdos Renyi (Small)
        & $46.80 \pm 20.47$
        & $34.00 \pm 11.55$
        & $25.00 \pm 7.81$
        & $15.20 \pm 4.32$
        & $8.60 \pm 4.82$
        & $\mathbf{0.20 \pm 0.40}$ \\

        Erdos Renyi (Large)
        & $151.60 \pm 12.09$
        & $130.20 \pm 11.47$
        & $93.80 \pm 31.12$
        & $53.80 \pm 8.34$
        & $29.20 \pm 8.05$
        & $\mathbf{1.40 \pm 1.50}$ \\

        Holme Kim (Small)
        & $74.00 \pm 14.74$
        & $51.20 \pm 11.47$
        & $29.00 \pm 7.75$
        & $13.20 \pm 6.65$
        & $10.60 \pm 2.70$
        & $\mathbf{0.00 \pm 0.00}$ \\

        Holme Kim (Large)
        & $408.00 \pm 26.40$
        & $253.20 \pm 50.71$
        & $182.60 \pm 24.73$
        & $55.20 \pm 12.63$
        & $59.00 \pm 3.74$
        & $\mathbf{3.40 \pm 1.85}$ \\

        Regular Expander (Small)
        & $87.60 \pm 22.58$
        & $58.60 \pm 12.44$
        & $29.00 \pm 7.75$
        & $15.40 \pm 6.65$
        & $11.00 \pm 4.89$
        & $\mathbf{0.00 \pm 0.00}$ \\

        Regular Expander (Large)
        & $144.80 \pm 6.90$
        & $118.80 \pm 12.59$
        & $112.60 \pm 10.97$
        & $141.60 \pm 69.47$
        & $37.20 \pm 4.71$
        & $\mathbf{2.00 \pm 0.89}$ \\

        Paley
        & $285.00 \pm 117.70$
        & $239.20 \pm 159.43$
        & $151.80 \pm 92.13$
        & $91.20 \pm 63.14$
        & $34.80 \pm 20.27$
        & $\mathbf{20.60 \pm 16.99}$ \\

        Complete
        & $46.00 \pm 15.04$
        & $46.00 \pm 15.04$
        & $34.80 \pm 16.42$
        & $30.00 \pm 2.54$
        & $3.40 \pm 1.14$
        & $\mathbf{0.00 \pm 0.00}$ \\
        \bottomrule
    \end{tabular}
    }
    \vspace{5pt}
    \caption{\textbf{Graph coloring.}
    Number of conflicting edges (lower is better). EMS reports mean $\pm$ standard deviation across five graphs per distribution. Baseline values are reproduced from \citet{oarga-ebm}. }
    \label{graph-color-results}
    \vspace{-20pt}
\end{table}

\paragraph{Quantitative Results.}
EMS achieves the lowest mean conflict count across all eight distributions (Table~\ref{graph-color-results}). It finds valid colorings for every evaluated Holme Kim (Small), Regular Expander (Small), and Complete graph. On Holme Kim (Large), it reduces mean conflicts from 59.0 for DiffEBM to 3.4. Paley graphs remain more difficult, with 20.6 mean conflicts for EMS compared with 34.8 for DiffEBM. These improvements use the same number of candidates: EMS requires 64,128 total evaluations per graph, compared with 64,320,128 for DiffEBM with PEM, approximately a 1,000$\times$ reduction, while using 39.8\% fewer parameters (Table~\ref{tab:inference-budget}).

\begin{figure}[h]
    \centering
    \includegraphics[width=\linewidth]{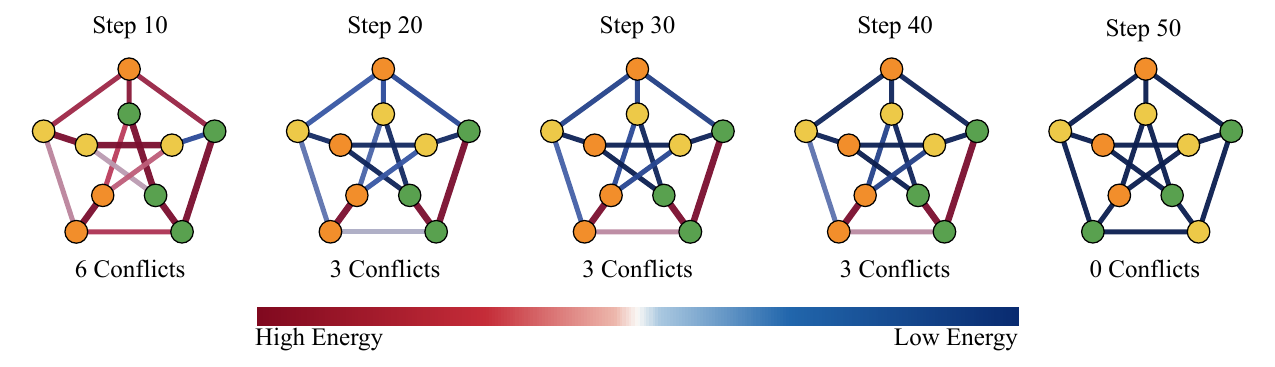}
    \caption{\textbf{Graph coloring refinement.} Conflicting edges decrease from six to zero in this example. Node colors show decoded assignments. Edge colors indicate learned local energies, from high (red) to low (blue).}
    \label{fig:qual-color}
    \vspace{-10pt}
\end{figure}

\paragraph{Qualitative Results.}
Figure~\ref{fig:qual-color} illustrates how the composed energy guides a candidate toward a valid coloring. Local energies change between predictions with identical decoded node colors. Search can therefore continue to refine the continuous assignment while the discrete conflict count remains unchanged. As energy continues to decrease, conflicts resolve after decoding.

\paragraph{Ablation Study.}
Contrastive supervision reduces conflicts, and all seven evaluated
search methods outperform DiffEBM on average. Increasing the candidate
count improves results, with diminishing gains beyond 128 candidates.
Even eight candidates outperform DiffEBM's reported configuration.
Full ablations and additional results appear in Appendix~\ref{app:color}.

\subsubsection{N-Queens}
\label{exp:n-queens}

\paragraph{Task and Setup.}
N-Queens tests whether composed energies for rows, columns, and diagonals can jointly enforce constraints. The task requires placing $N$ queens on an $N \times N$ board so that no two queens attack each other. EMS learns energies from valid row configurations and applies them across the board using the composition scheme of \citet{oarga-ebm}. We train separate models for 8-, 9-, and 10-Queens because the local input representation depends on board size. For 8-Queens, we compare against LwD \citep{ahn-lwd}, GFlowNets \citep{zhang-glownets}, DIFUSCO \citep{sun-difusco}, Fast T2T \citep{li-fastt2t}, and DiffEBM. The main EMS comparison uses GD with 128 candidates and 20 refinement steps.

\begin{figure}[htbp]
    \centering
    \begin{minipage}[t]{0.49\linewidth}
        \centering
        \vspace{0pt}
        \normalsize
        \renewcommand{\arraystretch}{1.25}
        \setlength{\tabcolsep}{5pt}
        \begin{tabular}{lcc}
            \toprule
            Model & Correct $\uparrow$ & Size $\uparrow$ \\
            \midrule
            LwD & 22 & 7.10 \\
            GFlowNets & 14 & 6.93 \\
            DIFUSCO & 17 & 6.94 \\
            Fast T2T & 41 & 7.38 \\
            DiffEBM & 97 & 7.97 \\
            EMS (Ours) & \textbf{100} & \textbf{8.00} \\
            \bottomrule
        \end{tabular}

        \captionsetup{font=small,skip=6pt}
        \captionof{table}{\textbf{8-Queens results.} Correct: valid boards out of 100 trials. Size: mean number of non-conflicting queens per board (maximum 8). Baseline results are from \citet{oarga-ebm}.}
        \label{tab:8-queens}
    \end{minipage}%
    \hfill
    \begin{minipage}[t]{0.45\linewidth}
        \centering
        \vspace{0pt}
        \includegraphics[width=\linewidth]{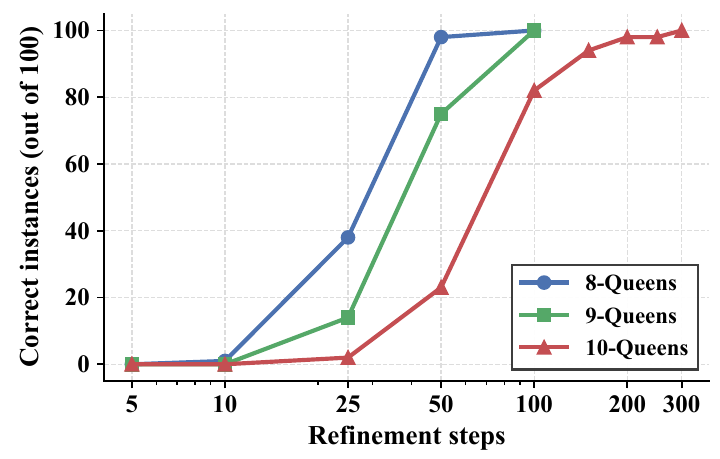}

        \captionsetup{font=small,skip=6pt}
        \captionof{figure}{\textbf{N-Queens refinement budget.} Valid boards out of 100 trials versus refinement steps. All board sizes use the inference settings chosen for 10-Queens.}
        \label{fig:queens-steps}
    \end{minipage}
    \vspace{-10pt}
\end{figure}

\paragraph{Quantitative Results.}
EMS solves all 100 trials of 8-Queens, compared with 97 for DiffEBM, while using 128 candidates rather than 1,024 (Table~\ref{tab:8-queens}). Its total evaluation count is 2,688 per instance, compared with 5,377,024 for DiffEBM with PEM, approximately 2,000$\times$ fewer evaluations, while using 34.9\% fewer parameters (Table~\ref{tab:inference-budget}). In a separate refinement-step sweep, larger boards require more steps to reach full success under shared inference settings (Figure~\ref{fig:queens-steps}). Additional refinement improves success within each board size without retraining.

\begin{figure}[h]
    \centering
    \includegraphics[width=\linewidth]{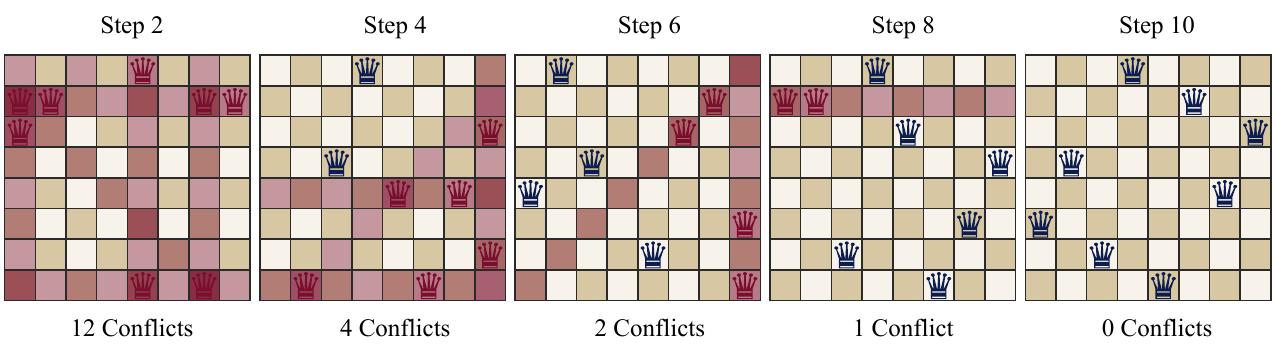}
    \captionsetup{font=small,skip=6pt}
    \vspace{-20pt}
    \caption{\textbf{8-Queens refinement.} Intermediate boards show the eight predicted queen locations before conflict filtering, with the number of attacking queen pairs below each board.}
    \label{fig:qual-queens}
    \vspace{-15pt}
\end{figure}

\paragraph{Qualitative Results.}
Figure~\ref{fig:qual-queens} shows an example in which refinement
resolves conflicts across the board and reaches a valid solution
at step 10. Although the model is trained on local configurations,
the composed objective guides changes to the complete assignment.

\paragraph{Ablation Study.}
As in graph coloring, contrastive supervision helps the learned
energy support solution search: removing it reduces success from
100 to 77 out of 100 trials. Searching more candidates also helps.
Increasing the candidate count from 64 to 128 raises success from 89 to 100. GD performs well, while ULA struggles under the evaluated settings. Full configurations and additional ablations appear in Appendix~\ref{app:queens}.

\subsubsection{3-SAT}
\label{exp:3-sat}

\paragraph{Task and Setup.}
3-SAT requires assigning Boolean values so that every clause, each containing three literals, is satisfied. Following \citet{oarga-ebm}, EMS learns clause-level energies and sums them
to search over complete assignments. We evaluate 100 SATLIB formulas with 20 variables and 91 clauses \citep{satlib}. Baselines include GCN \citep{kipf-graph}, DGL, DIFUSCO \citep{sun-difusco},
Fast T2T \citep{li-fastt2t}, NeuroSAT \citep{selsam-neurosat}, NSNet \citep{li-nsnet}, and DiffEBM, using results reported by \citet{oarga-ebm}. Our main EMS and DiffEBM comparison uses clause-level
pretraining without full-formula fine-tuning. EMS uses GD with 1,024 candidates and 100 refinement steps across three seeds.

\begin{figure}[t]
    \centering
    \begin{minipage}[t]{0.48\linewidth}
        \centering
        \vspace{0pt}
        \includegraphics[width=\linewidth]{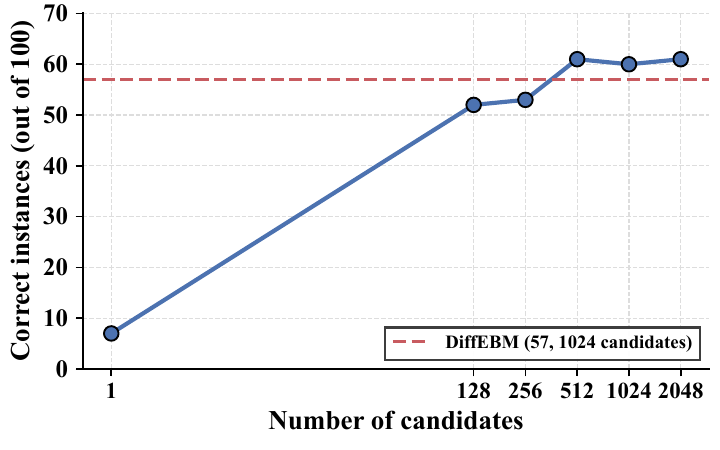}

        \captionsetup{font=small,skip=6pt}
        \captionof{figure}{\textbf{3-SAT candidate-count ablation.}
        Single-run success versus candidate count. The dashed line
        shows pretrained DiffEBM's reported result with 1,024 candidates.}
        \label{fig:3sat-particles}
    \end{minipage}%
    \hfill
    \begin{minipage}[t]{0.50\linewidth}
        \centering
        \vspace{0pt}
        \normalsize
        \setlength{\tabcolsep}{3pt}
        \renewcommand{\arraystretch}{1.1}
        \begin{tabular}{lcc}
            \toprule
            Model & Correct $\uparrow$ & Clauses (\%) $\uparrow$ \\
            \midrule
            GCN & 5 & 96.17 \\
            DGL & 10 & 95.20 \\
            DIFUSCO & 6 & 97.34 \\
            Fast T2T & 22 & 97.60 \\
            NeuroSAT & 8 & 97.42 \\
            NSNet & 58 & 98.56 \\
            DiffEBM & 57 & \textbf{99.51} \\
            EMS (Ours)
            & $\boldsymbol{64.7 \pm 0.3}$
            & $99.41 \pm 0.03$ \\
            \bottomrule
        \end{tabular}

        \captionsetup{font=small,skip=6pt}
        \captionof{table}{\textbf{3-SAT results.}
        Correct: solved formulas out of 100.
        Clauses: percentage of satisfied clauses.
        EMS reports mean $\pm$ standard error over three seeds.
        DiffEBM is evaluated without full-formula fine-tuning.}
        \label{tab:3-sat}
    \end{minipage}
    \vspace{-15pt}
\end{figure}

\paragraph{Quantitative Results.}
EMS solves an average of 64.7 formulas, compared with 57 for pretrained DiffEBM (Table~\ref{tab:3-sat}). DiffEBM achieves a slightly higher satisfied-clause percentage, at 99.51\% compared with 99.41\% for EMS. Thus, EMS finds more complete solutions, although it does not improve both metrics. With both methods using 1,024 candidates, EMS requires 103,424 total evaluations per formula, compared with 5,377,024 for DiffEBM with PEM, approximately a 52$\times$ reduction, while using 34.9\% fewer parameters (Table~\ref{tab:inference-budget}). DiffEBM reports solving 91 of 100 formulas after additional full-formula fine-tuning \citep{oarga-ebm}. That procedure is absent from the released code repository, so our comparison is restricted to its pretraining-only setting.

\paragraph{Ablation Study.}
Contrastive supervision is essential in the evaluated 3-SAT setting:
without it, EMS solves no formulas, similar to the near-zero success
reported for DiffEBM without contrastive supervision \citep{oarga-ebm}. Increasing the candidate count improves success, with little further gain beyond 512 candidates
(Figure~\ref{fig:3sat-particles}). Full ablations appear in Appendix~\ref{app:sat}.

\subsubsection{Crossword Puzzles}
\label{exp:crosswords}

\paragraph{Task and Setup.}
Crosswords extend the preceding constraint-satisfaction tasks to predictions conditioned on language clues. Each word must answer its clue and agree with intersecting words at shared letters. We evaluate on the Mini Crosswords benchmark \citep{yao-tot}. EMS learns a word-level energy conditioned on a precomputed clue embedding and composes these energies over the rows and columns, using the representation of \citet{oarga-ebm}. We compare against input-output prompting (IO), Chain of Thought (CoT), Tree of Thoughts (ToT) \citep{yao-tot}, and DiffEBM \citep{oarga-ebm}, using their reported baseline results. EMS uses GD with one candidate and 500 refinement steps.

\begin{figure}[htbp]
    \centering
    \begin{minipage}[t]{0.49\linewidth}
        \centering
        \vspace{0pt}
        \normalsize
        \setlength{\tabcolsep}{4pt}
        \renewcommand{\arraystretch}{1.7}
        \begin{tabular}{lcc}
            \toprule
            Model & Letter (\%) $\uparrow$ & Word (\%) $\uparrow$ \\
            \midrule
            IO & 38.70 & 14.00 \\
            CoT & 40.60 & 15.60 \\
            ToT & 78.00 & \textbf{60.00} \\
            DiffEBM & \textbf{80.40} & 50.50 \\
            EMS (Ours) & \textbf{80.40} & 51.00 \\
            \bottomrule
        \end{tabular}

        \captionsetup{font=small,skip=6pt}
        \captionof{table}{\textbf{Crossword results.} Accuracy at the letter and whole-word levels. EMS uses one candidate, compared with 1,024 candidates for DiffEBM. EMS matches DiffEBM's letter accuracy, while ToT achieves the highest word accuracy.}
        \label{tab:crosswords}
    \end{minipage}%
    \hfill
    \begin{minipage}[t]{0.49\linewidth}
        \centering
        \vspace{0pt}
        \includegraphics[width=\linewidth]{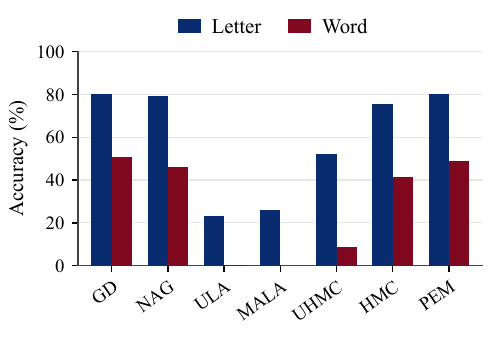}

        \captionsetup{font=small,skip=6pt}
        \captionof{figure}{\textbf{Crossword search methods.} Letter and word accuracy using the same trained energy with one candidate and different search methods.}
        \label{fig:crossword-search}
    \end{minipage}
    \vspace{-10pt}
\end{figure}

\paragraph{Quantitative Results.}
EMS matches DiffEBM's letter accuracy at 80.4\% and achieves slightly higher word accuracy, at 51.0\% compared with 50.5\% (Table~\ref{tab:crosswords}). It obtains these results with a single candidate: 501 total evaluations per puzzle, compared with 5,377,024 for DiffEBM with PEM, approximately a 10,700$\times$ reduction, while using 33.3\% fewer parameters (Table~\ref{tab:inference-budget}). ToT achieves higher word accuracy at 60.0\%, despite its lower letter accuracy of 78.0\%.

\begin{figure}[t]
    \centering
    \includegraphics[width=\linewidth]{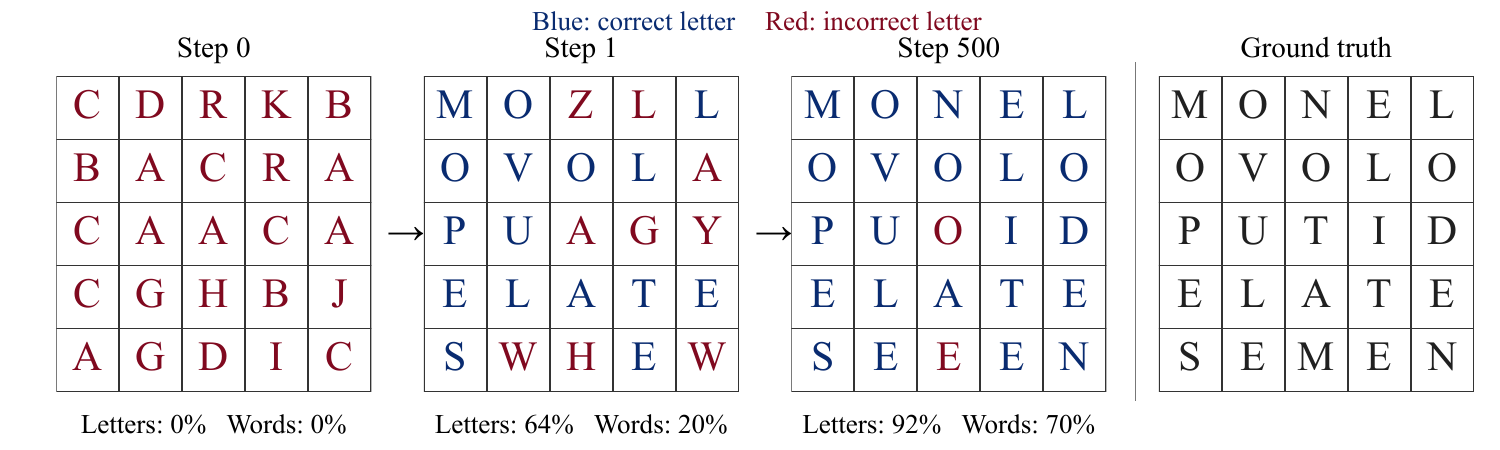}
    \captionsetup{font=small,skip=6pt}
    \caption{\textbf{Crossword refinement.}
    A selected example shows decoded predictions during energy minimization.
    Blue letters match the ground truth while red letters do not.
    Two letter errors remain in the final prediction.}
    \label{fig:qual-crosswords}
    \vspace{-15pt}
\end{figure}

\paragraph{Qualitative Results.}
Figure~\ref{fig:qual-crosswords} shows refinement from a random initialization to a grid with 23 of 25 letters and 7 of 10 words correct. The first update recovers several recognizable entries, and later updates correct additional letters. The two remaining letter errors affect three words because entries overlap, illustrating the difference between letter and word accuracy.

\paragraph{Ablation Study.}
Search method matters more than candidate count in this task. GD and PEM perform similarly, while ULA and MALA achieve at most 0.5\% word accuracy under the evaluated settings (Figure~\ref{fig:crossword-search}). Unlike N-Queens and 3-SAT, increasing the candidate count from one to 1,024 provides little benefit. Full configurations and ablations appear in Appendix~\ref{app:crosswords}.

\subsection{Planning}
\label{exp:planning}

\subsubsection{Shortest Path Finding}
\label{exp:path-finding}

\paragraph{Task and Setup.}
We evaluate shortest-path planning in directed graphs, training on 15-node graphs and testing on held-out 15-node and larger 25-node graphs. Given a graph, start, and goal, the model predicts a sequence of node visits. We use the benchmark and baseline results of \citet{du-ired}, comparing against diffusion, IREM, and IRED. The evaluation scores only the first action, which must follow a valid edge and decrease the shortest-path distance to the goal. EMS refines one candidate with 55 GD steps, matching IRED's budget of 110 model forward evaluations per instance.%

\begin{figure}[htbp]
    \centering
    \begin{minipage}[t]{0.49\linewidth}
        \centering
        \vspace{0pt}
        \normalsize
        \setlength{\tabcolsep}{6pt}
        \renewcommand{\arraystretch}{1.6}
        \begin{tabular}{lcc}
            \toprule
            Model & Similar $\uparrow$ & Larger $\uparrow$ \\
            \midrule
            Diffusion & 45.2 & 46.9 \\
            IREM & 90.4 & 88.4 \\
            IRED & 92.6 & 91.9 \\
            EMS (Ours) & \textbf{93.18} & \textbf{94.03} \\
            \bottomrule
        \end{tabular}

        \captionsetup{font=small,skip=6pt}
        \captionof{table}{\textbf{Shortest-path results.} First-action accuracy (\%) on 15-node (Similar) and 25-node (Larger) graphs. All models are trained on 15-node graphs. Baseline results are from \citet{du-ired}.}
        \label{tab:planning_compare}
    \end{minipage}%
    \hfill
    \begin{minipage}[t]{0.49\linewidth}
        \centering
        \vspace{0pt}
        \normalsize
        \setlength{\tabcolsep}{5pt}
        \renewcommand{\arraystretch}{1.0}
        \begin{tabular}{lcc}
            \toprule
            Method & Similar $\uparrow$ & Larger $\uparrow$ \\
            \midrule
            GD   & 92.6 & 93.3 \\
            NAG  & \textbf{93.5} & \textbf{94.0} \\
            ULA  & 67.1 & 66.1 \\
            MALA & 67.3 & 66.4 \\
            UHMC & 52.6 & 51.4 \\
            HMC  & 53.7 & 53.7 \\
            \bottomrule
        \end{tabular}

        \captionsetup{font=small,skip=6pt}
        \captionof{table}{\textbf{Shortest-path search methods.}
        First-action accuracy (\%) using one candidate and 55 updates
        per method on the same trained EMS energy.
        This separate evaluation uses a different random initialization
        from the main results.}
        \label{tab:abl-sp-sampler}
    \end{minipage}
    \vspace{-10pt}
\end{figure}

\paragraph{Quantitative Results.}
EMS achieves 93.18\% first-action accuracy on 15-node graphs and 94.03\% on 25-node graphs, improving on IRED by 0.58 and 2.13 percentage points, respectively (Table~\ref{tab:planning_compare}). Both methods use one candidate and 110 model forward evaluations per instance, while EMS uses 53.2\% fewer parameters (Table~\ref{tab:inference-budget}). The same trained EMS model is used for both graph sizes, demonstrating generalization to larger graphs.

\begin{figure}[htbp]
    \vspace{-5pt}
    \centering
    \includegraphics[width=\linewidth]{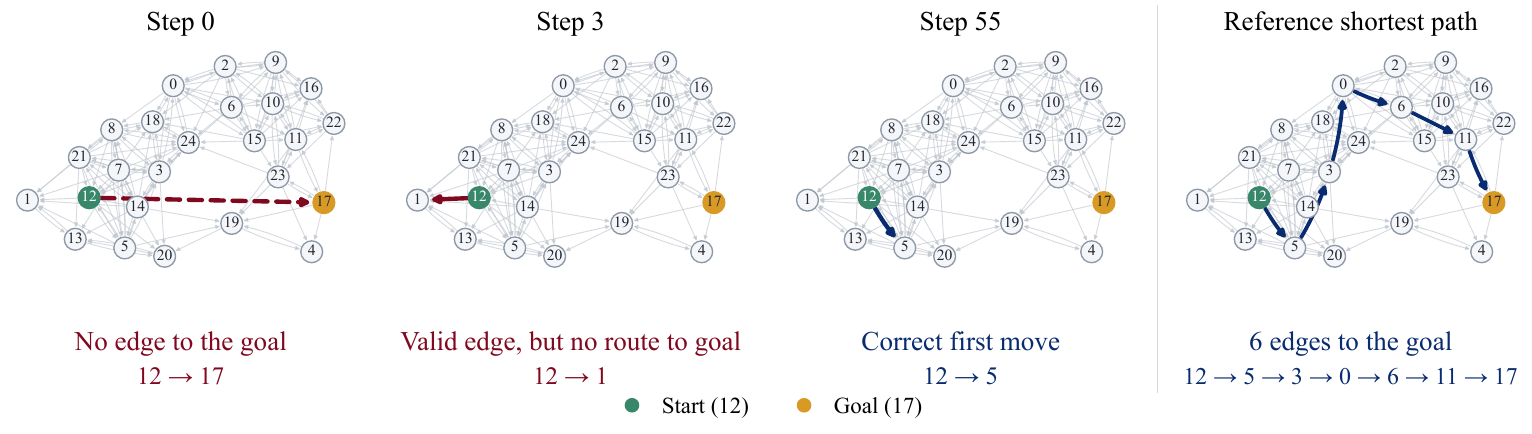}
    \captionsetup{font=small,skip=6pt}
    \caption{\textbf{Shortest-path refinement.}
        The green node denotes the start and the gold node denotes the goal.
        Highlighted arrows show the predicted first action during refinement,
        with a reference shortest path shown on the right as the ground truth. Red arrows are incorrect prediction while a blue arrow is correct.}
    \label{fig:sp_mcmc_evolution}
    \vspace{-10pt}
\end{figure}

\paragraph{Qualitative Results.}
Figure~\ref{fig:sp_mcmc_evolution} shows how the decoded first action changes during refinement on a 25-node graph. The initial prediction selects a nonexistent edge, while an intermediate prediction follows a valid edge from which the goal is unreachable. The final prediction selects a valid action along a shortest path, as shown in the reference ground truth.

\paragraph{Ablation Study.}
GD and NAG outperform the evaluated stochastic search methods (Table~\ref{tab:abl-sp-sampler}). For this model trained on complete instances, additional candidates modestly improve accuracy on 15-node graphs but do not consistently help on larger graphs. Selecting lower-energy candidates therefore does not necessarily improve out-of-distribution performance in this setting. Contrastive supervision improves accuracy on both graph sizes. Full configurations and ablations appear in Appendix~\ref{app:sp}.

\subsubsection{Maze Solving}
\label{exp:maze}

\paragraph{Task and Setup.}
We test full-instance trajectory planning on the Ghugare PointMaze suite \citep{ghugare-rl}, comparing EMS against Decision Diffuser (DD) \citep{ajay-generative}, a diffusion model that generates complete trajectories. Given start and goal configurations, each planner produces a fixed-horizon waypoint trajectory executed by a low-level controller. EMS learns an energy over complete trajectories, while DD generates plans through denoising without an explicit energy function. We report goal-reaching success over five seeds on Medium and Large mazes.

\begin{figure}[htbp]
    \vspace{-10pt}
    \centering
    \begin{minipage}[t]{0.40\linewidth}
        \centering
        \vspace{0pt}
        \begin{minipage}[c][1.65in][c]{\linewidth}
            \centering
            \includegraphics[
                width=\linewidth,
                height=1.65in,
                keepaspectratio
            ]{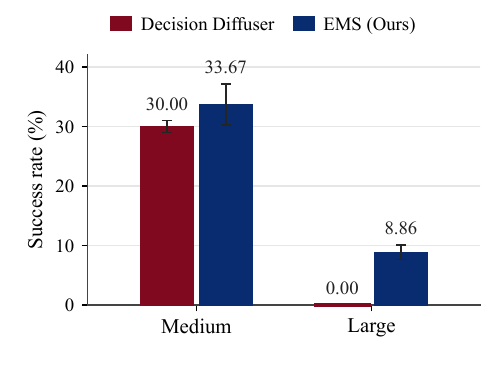}
        \end{minipage}
        \par
        \captionsetup{font=small,skip=6pt}
        \captionof{figure}{\textbf{PointMaze planning.} Mean goal-reaching success across five seeds. Error bars indicate standard deviations.}
        \label{fig:maze-success}
    \end{minipage}%
    \hfill
    \begin{minipage}[t]{0.58\linewidth}
        \centering
        \vspace{0pt}
        \begin{minipage}[c][1.65in][c]{\linewidth}
            \centering
            \includegraphics[width=\linewidth]{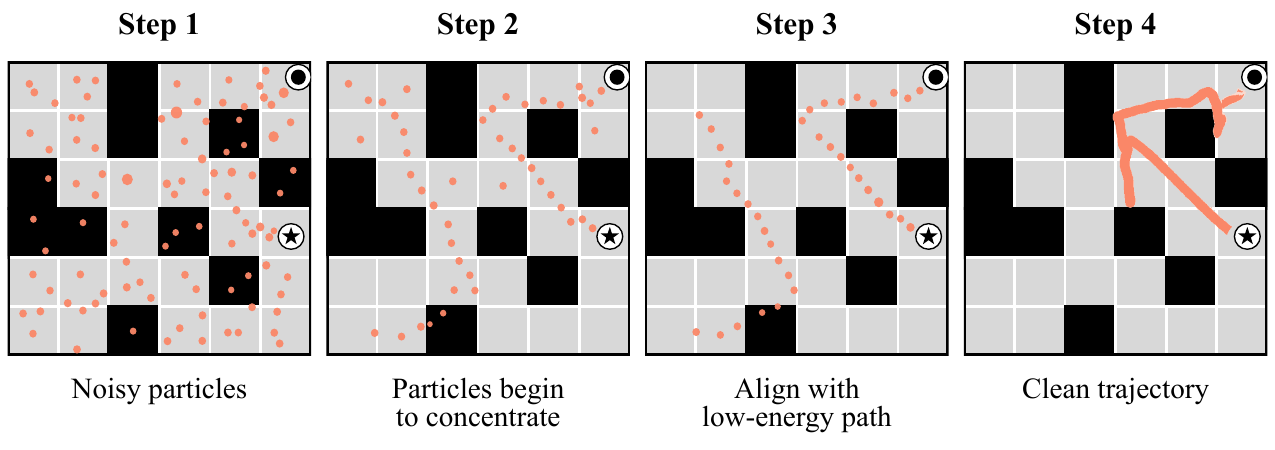}
        \end{minipage}
        \par
        \captionsetup{font=small,skip=6pt}
        \captionof{figure}{\textbf{Maze refinement schematic.} Illustration of waypoint refinement from noise toward a start-to-goal trajectory. The start is marked by a circle and the goal by a star.}
        \label{fig:maze_rollouts}
    \end{minipage}
    \vspace{-10pt}
\end{figure}

\paragraph{Quantitative Results.}
EMS achieves 33.67\% mean success on Medium mazes and 8.86\% on Large mazes, compared with 30.00\% and 0.00\% for DD (Figure~\ref{fig:maze-success}). Both methods use one candidate, but EMS requires 50 and 75 model evaluations on Medium and Large, respectively, compared with 512 for DD: approximately 10.2$\times$ and 6.8$\times$ fewer evaluations (Table~\ref{tab:inference-budget}). Although EMS improves over DD, success remains low on Large mazes. Compositional planners such as GSC and CompDiffuser report substantially higher success on this benchmark \citep{luo-stitching}.

\paragraph{Ablation Study.}
ULA performs best on Medium mazes, while GD performs best on Large mazes among the evaluated search methods. The preferred EqM target scale and inference step size also vary by environment.
Full ablations appear in Appendix~\ref{app:maze}.

\subsubsection{Trajectory Stitching}
\label{exp:trajectory-stitching}

\paragraph{Task and Setup.}
We test whether EMS can assemble longer plans from short segments on OGBench PointMaze \texttt{stitch} using the CompDiffuser pipeline \citep{luo-stitching}. Like DD, CompDiffuser is a diffusion planner rather than an explicit energy-based model. EMS instead learns an energy function over short trajectory segments and refines them through energy minimization conditioned on neighboring overlaps. We select the candidate with the smallest overlap mismatch, stitch its segments into a complete trajectory, and execute it with a low-level controller. We measure goal-reaching success on Medium, Large, and Giant mazes against reported results for GCBC \citep{gcbc-1,gcbc-2}, GCIVL and GCIQL \citep{gci}, QRL \citep{qrl}, CRL \citep{crl}, HIQL \citep{hiql}, GSC \citep{gsc}, and CompDiffuser \citep{luo-stitching}.

\begin{table}[htbp]
    \centering
    \setlength{\tabcolsep}{5pt}
    \resizebox{\linewidth}{!}{%
    \begin{tabular}{lccccccccc}
        \toprule
        PointMaze & GCBC & GCIVL & GCIQL & QRL
                  & CRL & HIQL & GSC & CompDiffuser & EMS (Ours) \\
        \midrule
        Medium & 23 & 70 & 21 & 80 & 0 & 74
               & \textbf{100} & \textbf{100} & \textbf{100} \\
        Large  & 7 & 12 & 31 & 84 & 0 & 13
               & \textbf{100} & \textbf{100} & 70 \\
        Giant  & 0 & 0 & 0 & 50 & 0 & 0
               & 29 & \textbf{68} & 8 \\
        \bottomrule
    \end{tabular}%
    }
    \vspace{5pt}
    \caption{\textbf{Trajectory stitching on OGBench PointMaze.}
    Success rates (\%). Baselines are five-seed means from
    \citet{luo-stitching}. EMS uses one planner seed over 100 problems.}
    \label{tab:trajectory-stitching}
    \vspace{-15pt}
\end{table}

\paragraph{Quantitative Results.}
Table~\ref{tab:trajectory-stitching} reports goal-reaching success on OGBench PointMaze. On Medium, EMS solves all 100 problems, matching CompDiffuser with 6,000 model forward evaluations per planning call versus 12,000, a $2\times$ reduction. On Large, EMS achieves 70\% success versus 100\% at the same evaluation budget. On Giant, EMS achieves 8\% success versus 68\%, revealing difficulties with longer plans that we discuss below. All three comparisons use 40 candidates and 50 refinement sweeps, with three, six, and eight segments on Medium, Large, and Giant, respectively.

\begin{figure}[t]
    \centering
    \includegraphics[width=\linewidth]{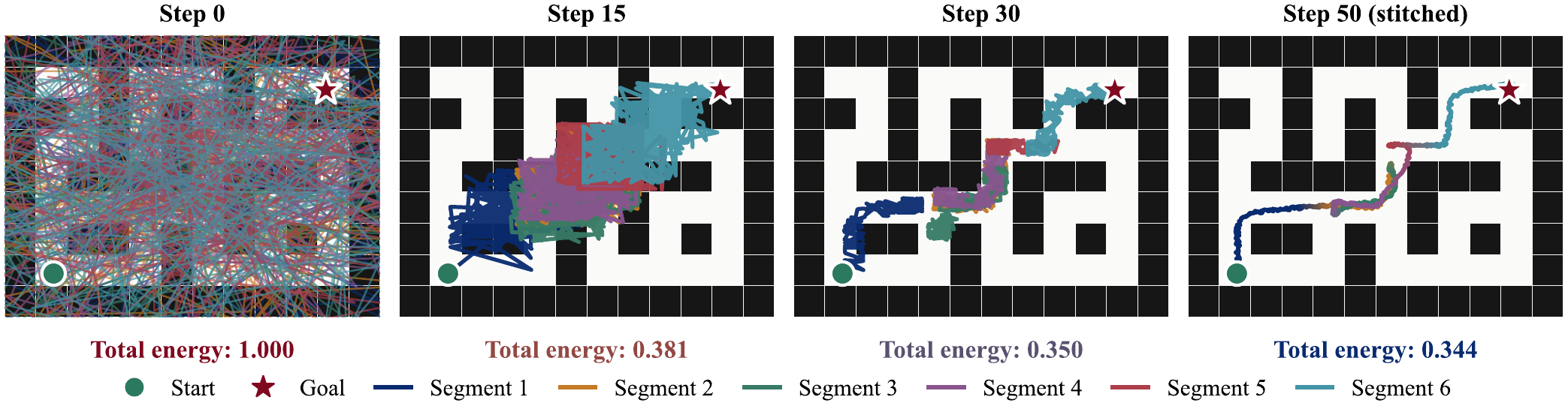}
    \caption{\textbf{Trajectory refinement on Large PointMaze.}
    Colors distinguish trajectory segments, with the start and goal
    marked by a circle and star. The final panel shows the stitched
    plan, with colors blended across overlaps. Energy values sum the
    underlying segment energies and are normalized by the initial sum.}
    \label{fig:stitch-refinement}
    \vspace{-15pt}
\end{figure}

\paragraph{Qualitative Results.}
Figure~\ref{fig:stitch-refinement} follows one candidate as refinement organizes noisy segments into a start-to-goal plan. The final stitched trajectory reaches the goal in a controller rollout, although some backtracking remains near segment overlaps. This suggests that successful execution does not necessarily require smooth transitions between segments with EMS.

\paragraph{Ablation Study.}
The preferred overlap guidance varies by maze: Medium and Giant use 1.0, while Large benefits from 0.5, unlike CompDiffuser's shared guidance setting. Additional GD steps do not improve success, and changing the segment count offers little benefit, with extreme counts causing failures. We therefore retain CompDiffuser's segment counts. Across the tested settings, all three mazes perform best with target scale $\lambda=8$ and step size $0.01$. Full ablations appear in Appendix~\ref{app:traj-stitching}.

\paragraph{Discussion.}
Our trajectory-stitching implementation refines segments conditioned on neighboring overlaps rather than jointly minimizing a sum of segment energies, as in our compositional reasoning tasks. Coordinating these segments remains difficult on larger mazes, although our experiments do not isolate the cause of the gap with CompDiffuser. Future work could investigate jointly optimizing complete trajectories through composed time-independent energies. Related work, ECD \citep{sun-planning}, constructs a global objective from local diffusion-derived energy potentials and accounts for interactions at segment boundaries using pretrained diffusion models.

%% file: sections/limitations-and-conclusion.tex
\section{Limitations and Conclusion}
\vspace{-5pt}
\label{sec:limitations-and-conclusions}

\paragraph{Limitations.}
EMS can require many refinement steps or candidates when initialized from Gaussian noise. Learned initializations or improved search methods could reduce this computation. Although the learning objective is shared, architectures and search settings remain task dependent. Trajectory stitching also remains unreliable on larger mazes. Future work could explore jointly optimizing a sum of time-independent segment energies and fine-tuning this objective on complete trajectories to account for interactions between segments.

\paragraph{Conclusion.}
We present EMS, a unified framework for reasoning and planning through a shared learning objective and time-independent energy minimization. Across four reasoning tasks, EMS achieves competitive solution quality with substantially fewer model evaluations and fewer parameters than the evaluated diffusion-based EBM baselines. Planning experiments demonstrate that the same formulation supports action selection and trajectory generation, while revealing challenges in coordinating short segments into reliable long-horizon plans.

%% file: sections/appendix.tex
\section{Additional Method Details}
\label{app:method}

\subsection{Energy Parameterization and Training}
\label{app:energy-training}
\paragraph{Energy Parameterization.}
We parameterize the scalar energy using the squared norm of a neural network output:
\begin{equation}
    E_\theta(\mathbf{x},\mathbf{y})
    =
    \frac{1}{2}
    \left\|
        \mathbf{z}_\theta(\mathbf{x},\mathbf{y})
    \right\|_2^2,
\end{equation}
where $\mathbf{z}_\theta$ may be scalar- or vector-valued, depending on the backbone. This construction yields a nonnegative energy, whose gradient with respect to the candidate $\mathbf{y}$ is computed using automatic differentiation.

For full-instance search and compositional reasoning, the problem conditions remain fixed during refinement. Trajectory stitching instead refines each segment conditioned on the current overlapping portions of its neighbors. These neighboring values are held fixed when computing the current segment's gradient and refreshed between updates. The learned model remains time-independent, but its conditioning context changes as the segments are refined. This procedure differs from jointly differentiating a sum of local constraint energies.

\paragraph{Backbone Architectures.}
The reasoning models use residual MLPs derived from the corresponding diffusion baselines, with time-conditioning components removed. Each residual block contains LayerNorm without affine parameters, ReLU activations, and three linear layers. Hidden widths, output dimensions, and conditioning inputs depend on the task. Shortest-path planning uses IRED's spatial-temporal graph convolutional backbone without time conditioning.

For full-instance Ghugare PointMaze planning, we use the Decision Diffuser trajectory U-Net with its timestep input fixed to zero during training and inference. This removes dependence on diffusion time while retaining the time-embedding layers.

Trajectory stitching uses a CompDiffuser-style trajectory U-Net with neighboring-overlap conditioning. Models are trained separately for each task and maze environment. They share the energy formulation and learning objective, but not learned parameters. Architecture and conditioning details appear in Appendices~\ref{app:reasoning} and~\ref{app:planning}.

\paragraph{Gradient Supervision.}
For each training example, we independently sample Gaussian noise and an interpolation coefficient $\gamma\sim\mathcal{U}(0,1)$, then construct the corrupted candidate using Eq.~\eqref{eq:interpolation}. The EqM target uses $c(\gamma)=(1-\gamma)$. The corruption coefficient is not provided to the energy network. The retained timestep input in the Ghugare implementation is fixed to zero.

We compute the energy gradient with respect to the corrupted candidate using automatic differentiation, retaining the computation graph for training. Backpropagating the EqM loss requires mixed derivatives with respect to candidate values and model parameters, but does not unroll a refinement trajectory. Task-specific loss weighting and treatment of start and goal positions are described with the corresponding experiments.

\paragraph{Contrastive Supervision.}
When contrastive supervision is enabled, the EqM and contrastive terms share the same corrupted positive. Each associated negative uses the positive's interpolation coefficient and Gaussian noise, as described in Section~\ref{subsec:eqm}. We compute the contrastive term using cross-entropy over negative energy scores, with the positive designated as the correct class. Negatives are constructed through task-specific perturbations rather than an inner search chain.

The objective is $\mathcal{L}=\mathcal{L}_{\mathrm{EqM}}+\beta\mathcal{L}_{\mathrm{CL}}$. Crossword and PointMaze models, including trajectory stitching, use EqM alone ($\beta=0$). Perturbation rules and contrastive weights appear in Appendices~\ref{app:reasoning} and~\ref{app:planning}.

\paragraph{Optimization and Checkpoints.}
The reasoning models use AdamW, with an exponential moving
average (EMA) of the model parameters. Evaluation uses
standard or EMA weights as specified for each task.
In the released reasoning training scripts, graph coloring
and N-Queens checkpoints are selected by the lowest
training loss, while 3-SAT and crossword checkpoints
are selected by the lowest validation loss.

Shortest-path and PointMaze models are trained using Adam and evaluated using EMA weights. Learning rates, weight decay, batch sizes, training budgets, EMA settings, and checkpoint-selection procedures for all tasks appear in Appendices~\ref{app:reasoning} and~\ref{app:planning}.

\subsection{Search Methods}
\label{app:search-methods}

Section~\ref{sec:ems} describes GD, ULA, and PEM. Here we provide additional details for the implementations used in our experiments. For a fixed instance $\mathbf{x}$, let $E(\mathbf{y})$ denote the full-instance or composed reasoning energy, omitting the candidate index when updates operate independently. Trajectory stitching instead uses conditional segment updates with changing neighboring context, as described in Appendix~\ref{app:traj-stitching}.

\paragraph{Nesterov Accelerated Gradient (NAG).}
NAG uses momentum and evaluates the gradient at a lookahead position:
\begin{equation}
\begin{aligned}
    \mathbf{v}^{k+1}
    &=
    \mu\mathbf{v}^{k}
    -
    \eta\nabla E(\mathbf{y}^{k}+\mu\mathbf{v}^{k}),\\
    \mathbf{y}^{k+1}
    &=
    \mathbf{y}^{k}+\mathbf{v}^{k+1},
\end{aligned}
\end{equation}
where $\eta>0$ is the step size and $\mu\in[0,1)$ is the momentum coefficient. Velocity is initialized to zero when the sampler is initialized. State resets between evaluation instances are discussed below.

\paragraph{Metropolis-Adjusted Langevin Algorithm (MALA).}
MALA augments a Langevin proposal with an acceptance test. Given a candidate $\mathbf{y}$, we draw $\mathbf{y}'$ from
\begin{equation}
    q(\mathbf{y}'\mid\mathbf{y})
    =
    \mathcal{N}\!\left(
        \mathbf{y}';
        \mathbf{y}-\eta\nabla E(\mathbf{y}),
        2\eta\mathbf{I}
    \right),
\end{equation}
where $\eta>0$ is the step size. The proposal is accepted with probability
\begin{equation}
    \alpha(\mathbf{y},\mathbf{y}')
    =
    \min\!\left\{
        1,\,
        \frac{
            \exp[-E(\mathbf{y}')]
            q(\mathbf{y}\mid\mathbf{y}')
        }{
            \exp[-E(\mathbf{y})]
            q(\mathbf{y}'\mid\mathbf{y})
        }
    \right\}.
\end{equation}
Otherwise, the candidate remains unchanged. The proposal correction requires evaluating the energy and its gradient at both the current and proposed candidates.

\paragraph{Hamiltonian Methods (UHMC and HMC).}
These methods introduce auxiliary momentum $\mathbf{r}$ and define
\begin{equation}
    H(\mathbf{y},\mathbf{r})
    =
    E(\mathbf{y})+\frac{1}{2}\|\mathbf{r}\|_2^2.
\end{equation}
Momentum is sampled from a standard Gaussian or partially refreshed according to
\begin{equation}
    \mathbf{r}
    \leftarrow
    \rho\mathbf{r}
    +
    \sqrt{1-\rho^2}\,\boldsymbol{\xi},
    \qquad
    \boldsymbol{\xi}\sim\mathcal{N}(\mathbf{0},\mathbf{I}),
\end{equation}
where $\rho\in[0,1)$ controls momentum persistence. Starting from the refreshed momentum, each proposal performs $L$ leapfrog steps:
\begin{equation}
\begin{aligned}
    \mathbf{r}^{\ell+\frac{1}{2}}
    &=
    \mathbf{r}^{\ell}
    -
    \frac{\eta}{2}\nabla E(\mathbf{y}^{\ell}),\\
    \mathbf{y}^{\ell+1}
    &=
    \mathbf{y}^{\ell}
    +
    \eta\mathbf{r}^{\ell+\frac{1}{2}},\\
    \mathbf{r}^{\ell+1}
    &=
    \mathbf{r}^{\ell+\frac{1}{2}}
    -
    \frac{\eta}{2}\nabla E(\mathbf{y}^{\ell+1}).
\end{aligned}
\end{equation}
UHMC retains the resulting position without an acceptance test. The implementation labeled HMC accepts the proposed position with probability
\begin{equation}
    \alpha
    =
    \min\!\left\{
        1,\,
        \exp\!\left[
            H(\mathbf{y}^{0},\mathbf{r}^{0})
            -
            H(\mathbf{y}^{L},\mathbf{r}^{L})
        \right]
    \right\},
\end{equation}
and otherwise retains the previous position.

In the released implementation used for these experiments, the final proposal momentum $\mathbf{r}^{L}$ is retained even when the position proposal is rejected. With persistent momentum, this differs from standard HMC rejection handling. The corresponding results therefore describe this implemented search variant rather than a standard persistent-HMC sampler. When momentum is independently resampled at every update, the retained value is discarded before the next proposal. Step sizes, leapfrog counts, and momentum settings appear with the corresponding task configurations.

\paragraph{PEM Implementation.}
PEM resamples candidates with replacement using weights proportional to $\exp[-E(\mathbf{y}_p)]$, as described in the main text \citep{oarga-ebm}. Our reasoning implementation computes energies and gradients before resampling and reuses each selected ancestor's gradient for its descendants. Independent Gaussian perturbations diversify duplicated candidates. The perturbation scale is either specified directly as $\sigma$ or set to $\sqrt{2\eta}$ for the ULA-based variant.

\paragraph{Task-Specific Implementation Details.}
Graph-coloring evaluation clamps candidate coordinates to $[-1,1]$ after every search update, including accepted or rejected MALA and HMC updates. These runs therefore include a projection beyond the updates described above.

Graph coloring, N-Queens, and 3-SAT reset stored velocity and momentum between instances or trials. The released crossword evaluation instead reuses the sampler across puzzles without resetting these states. Its NAG and persistent UHMC/HMC results consequently include state carried from the preceding puzzle and may depend on evaluation order. This does not affect the main crossword results, which use stateless GD.

\paragraph{Evaluation and Interpretation.}
We use these methods as finite-budget search procedures rather than to obtain calibrated Gibbs samples. The implementation differences above should be considered when interpreting the sampler comparisons. In particular, they do not establish the relative performance of corrected standard implementations.

For reasoning and full-instance planning, multiple candidates are ranked by final energy before decoding or execution. Trajectory stitching uses its task-specific composition and selection procedure, described in Appendix~\ref{app:traj-stitching}. Search settings and comparisons appear in Appendices~\ref{app:reasoning} and~\ref{app:planning}.

Acceptance tests, proposal checks, and leapfrog integration can require multiple model evaluations per update. Equal update counts therefore need not imply equal inference budgets. Appendix~\ref{app:inference-budget} details our accounting.

\subsection{Inference Budget}
\label{app:inference-budget}

We report model parameter counts, model forward evaluations (NFE) per candidate, candidate counts, and total evaluations in Table~\ref{tab:inference-budget}. NFE includes evaluations used for refinement, guidance, resampling, and final energy-based selection. The candidate-weighted total is
\begin{equation}
    N_{\mathrm{total}}
    =
    P\,N_{\mathrm{candidate}},
\end{equation}
where $P$ is the number of candidates and $N_{\mathrm{candidate}}$ is the number of model forward evaluations per candidate.

Candidates and guidance branches may be evaluated in batches, so these totals do not count sequential batched calls. For compositional reasoning, one evaluation covers all local factors of the objective for one candidate. For trajectory stitching, we count evaluations across all segments of each candidate trajectory. Planning budgets refer to the initial plan-generation call and exclude controller evaluations and subsequent replanning.

\paragraph{Parameter Counts.}
We count the registered parameters of one model, including its conditioning networks, without multiplying by candidate or segment counts. EMA copies, optimizer state, and external controllers are excluded. The reasoning and shortest-path EMS models remove time-conditioning components. The stitching model also removes time conditioning from the trajectory U-Net and its overlap encoders.

For full-instance Ghugare PointMaze planning, EMS retains the Decision Diffuser backbone and its time-embedding layers but fixes the timestep input to zero during training and inference. Its energy is therefore time-independent, although the embedding itself need not be zero. This implementation does not provide a parameter reduction, and we do not separately evaluate the effect of retaining these layers.

\begin{table}[t]
    \centering
    \setlength{\tabcolsep}{4pt}
    \resizebox{\linewidth}{!}{%
    \begin{tabular}{llrrrr}
        \toprule
        Task & Method & Parameters & NFE/candidate
             & Candidates & Total evaluations \\
        \midrule
        Graph coloring
        & DiffEBM + PEM & 2,632,449 & 502,501 & 128 & 64,320,128 \\
        & EMS          & 1,584,385 & 501     & 128 & 64,128 \\

        \midrule
        8-Queens
        & DiffEBM + PEM & 608,641 & 5,251 & 1,024 & 5,377,024 \\
        & EMS          & 396,417 & 21    & 128   & 2,688 \\

        \midrule
        3-SAT
        & DiffEBM + PEM & 608,385 & 5,251 & 1,024 & 5,377,024 \\
        & EMS          & 396,161 & 101   & 1,024 & 103,424 \\

        \midrule
        Crosswords
        & DiffEBM + PEM & 19,271,298 & 5,251 & 1,024 & 5,377,024 \\
        & EMS          & 12,861,058 & 501   & 1     & 501 \\

        \midrule
        Path finding
        & IRED & 55,937 & 110 & 1 & 110 \\
        & EMS  & 26,177 & 110 & 1 & 110 \\

        \midrule
        Ghugare Medium
        & Decision Diffuser & 35,766,946 & 512 & 1 & 512 \\
        & EMS               & 35,766,946 & 50  & 1 & 50 \\

        \midrule
        Ghugare Large
        & Decision Diffuser & 35,766,946 & 512 & 1 & 512 \\
        & EMS               & 35,766,946 & 75  & 1 & 75 \\

        \midrule
        OGBench Stitch Medium
        & CompDiffuser & 92,927,138 & 300 & 40 & 12,000 \\
        & EMS         & 87,366,018 & 150 & 40 & 6,000 \\

        \midrule
        OGBench Stitch Large
        & CompDiffuser & 92,927,138 & 600 & 40 & 24,000 \\
        & EMS & 87,366,018 & 600 & 40 & 24,000 \\ \\

        \midrule
        OGBench Stitch Giant
        & CompDiffuser & 92,927,138 & 800 & 40 & 32,000 \\
        & EMS         & 87,366,018 & 400 & 40 & 16,000 \\
        \bottomrule
    \end{tabular}%
    }
    \vspace{5pt}
    \caption{\textbf{Inference budgets and model sizes.}
    Parameters count one model. Total evaluations multiply
    NFE per candidate by the candidate count.
    Planning counts cover the initial plan-generation call.
    Both stitching methods use 40 candidates and 50 sweeps.
    EMS uses guidance 1 on Medium and 0.5 on Large.
    The released CompDiffuser configuration uses guidance 2.}
    \label{tab:inference-budget}
    \vspace{-20pt}
\end{table}

\paragraph{DiffEBM with PEM.}
The released PEM implementation \citep{oarga-ebm} performs a denoising rollout at each diffusion timestep, followed by an additional denoising update. With $T$ diffusion timesteps, this requires
\begin{equation}
    N_{\mathrm{denoise}}
    =
    \sum_{i=1}^{T}i+T
    =
    \frac{T(T+1)}{2}+T
\end{equation}
denoising evaluations per candidate. It also evaluates energies once per timestep for resampling and once after refinement for final selection. Thus,
\begin{equation}
    N_{\mathrm{DiffEBM+PEM}}
    =
    \frac{T(T+1)}{2}+2T+1.
\end{equation}
Graph coloring uses $T=1{,}000$, giving 502,501 evaluations per candidate. N-Queens, 3-SAT, and crosswords use $T=100$, giving 5,251. These counts describe the released PEM procedure rather than diffusion inference in general.

\paragraph{EMS Reasoning and Shortest Path.}
The main reasoning configurations use GD or ULA, each requiring one energy evaluation per refinement update. An additional evaluation scores the final candidates for selection, giving $N_{\mathrm{EMS}}=K+1$ for $K$ updates. Graph coloring and crosswords use 500 updates, 8-Queens uses 20, and 3-SAT uses 100.

The main shortest-path configuration uses 55 GD updates with an energy check after each proposal. Each update evaluates the current candidate to obtain its energy gradient and evaluates the proposed candidate to reject energy-increasing steps. This gives 110 model forward evaluations for one candidate. The main training-time evaluation directly decodes that candidate without an additional final scoring call. The separate inference script used for search ablations also scores final candidates, adding one evaluation per candidate beyond the refinement count.

Other search methods can require different numbers of evaluations per update. MALA evaluates both current and proposed candidates, while Hamiltonian methods evaluate gradients across multiple leapfrog steps.

\paragraph{IRED.}
The released default IRED configuration \citep{du-ired} uses ten diffusion timesteps. Each timestep performs one reverse denoising evaluation followed by five refinement updates. Each refinement update requires one evaluation for the energy gradient and another to score the proposed candidate. The resulting count is
\begin{equation}
    N_{\mathrm{IRED}}
    =
    10(1+2\cdot5)
    =
    110.
\end{equation}
The main EMS and IRED shortest-path comparisons therefore use the same candidate count and number of model forward evaluations per instance.

\paragraph{Full-Instance PointMaze Planning.}
For the recorded Ghugare configurations, Decision Diffuser uses 512 denoising steps and one candidate. The released maze sampler uses one backbone evaluation per step without classifier-free guidance, giving 512 evaluations per plan.

EMS uses one candidate with 50 refinement updates on Medium and 75 on Large. Each GD or ULA update requires one energy evaluation. The implementation skips final energy ranking when only one candidate is used, giving 50 and 75 evaluations, respectively. These counts combine the recorded experiment settings with the corresponding inference implementations.

\paragraph{PointMaze Trajectory Stitching.}
Both methods generate 40 candidate plans using 50 refinement or denoising sweeps. The released initial segment counts are $S=3$, $6$, and $8$ for Medium, Large, and Giant, respectively. For $B$ evaluated guidance branches, the number of model forward evaluations per candidate is
\begin{equation}
    N_{\mathrm{stitch}}=50SB.
\end{equation}

On Medium, EMS uses guidance 1, which reduces to the conditional energy and requires one branch ($B=1$). This gives 150 evaluations per candidate and 6,000 across 40 candidates. On Large, EMS uses guidance 0.5, combining conditional and dropped-context energies and requiring two branches ($B=2$). With six segments, this gives 600 evaluations per candidate and 24,000 in total.

CompDiffuser's released configuration uses guidance 2 and evaluates both branches. Its initial planning budgets are therefore 12,000, 24,000, and 32,000 evaluations on Medium, Large, and Giant. EMS uses half this budget on Medium and matches it on Large. Although branches and candidates may be batched, each contributes to the count. Overlap-based selection and segment blending require no additional neural-network evaluations.

For Large, CompDiffuser's paper lists five segments whereas its released script uses six. The listed baseline budget therefore describes the released configuration rather than an independently verified budget for the published result.

Giant permits up to ten replanning calls, each generating 40 new candidates. These additional calls are excluded from the table, and their costs depend on the segment count used for each replan. Fewer forward evaluations do not necessarily imply proportionally lower runtime.

\section{Reasoning Experiments}
\label{app:reasoning}

The search-method comparisons below report the implementations used in the original evaluations. Appendix~\ref{app:search-methods} documents their update rules and implementation details, including persistent-HMC rejection handling, graph-coloring clipping, and momentum carried between crossword puzzles.

\subsection{Graph Coloring}
\label{app:color}

\paragraph{Data and Representation.}
We follow the graph-coloring benchmark of \citet{oarga-ebm},
evaluating five graphs from each of eight distributions:
small and large Erd\H{o}s--R\'enyi, Holme--Kim, and regular
expander graphs, together with Paley and complete graphs.
The supplied chromatic number determines the number of
available colors at evaluation.

Training uses local colored edges rather than complete graphs.
Each endpoint is represented by a 14-dimensional one-hot vector,
giving a 28-dimensional edge representation. The training set
contains all $14\times13=182$ ordered pairs of distinct colors.
We sample these pairs with replacement, drawing 50,000 examples
per training epoch. Consequently, training does not require
solutions for the complete evaluation graphs.

\paragraph{Model and Training.}
The energy network is a residual MLP with embedding width 256,
three residual blocks, MLP ratio 2, and scalar output before
the squared-energy transformation described in
Appendix~\ref{app:energy-training}.
We train for 1,024 epochs with batch size 1,024 using AdamW,
learning rate $10^{-4}$, and weight decay $0.01$.
The main configuration uses $\lambda=4$,
$\beta=1$, and $c(\gamma)=(1-\gamma)$.
We maintain EMA weights with decay $0.9999$, save the checkpoint
with the lowest training loss, and use its EMA weights for
evaluation.

\paragraph{Contrastive Negatives.}
Each valid edge produces two negative examples.
The first assigns both endpoints the same color, chosen
uniformly from the two positive colors, with each nonzero
entry independently drawn from $\mathcal{U}(0.5,1)$.
The second retains the positive edge but adds an extra
nonzero entry, drawn from $\mathcal{U}(0.01,1)$, at a randomly
selected inactive coordinate. These negatives represent
a same-color conflict and an invalid multi-color endpoint,
respectively. The positive and both negatives share the
same interpolation coefficient and Gaussian noise when
constructing the training losses.

\paragraph{Composition and Decoding.}
For a graph with $n$ nodes and chromatic number $k$, each
candidate is a continuous tensor in $\mathbb{R}^{n\times k}$.
We pad each endpoint representation with zeros to 14
coordinates and concatenate the endpoints of every edge.
The search objective sums the resulting local energies
over the graph's unique undirected edges.

The main configuration initializes 128 candidates from
Gaussian noise and applies 500 ULA updates with step size
$10^{-2}$. After each update, candidate
coordinates are clamped to $[-1,1]$. We select the candidate
with the lowest final composed energy and decode each node's
color by taking the argmax over its $k$ coordinates.
The metric is the number of edges whose endpoints receive
the same decoded color.

\paragraph{Baselines and Reporting.}
The main baseline results are reproduced from
\citet{oarga-ebm}, including GCN, GAT, XLVIN, GNN-GCP,
and DiffEBM. Both EMS and DiffEBM use 128 candidates in
the main graph-coloring comparison. Their evaluation budgets
are detailed in Appendix~\ref{app:inference-budget}.

Table~\ref{graph-color-results} reports the mean and standard
deviation across five graphs within each distribution.
The summary ablations below report the unweighted mean of
the eight distribution means. These averages summarize
conflict counts across the benchmark. They are not
uncertainties over training seeds.

\paragraph{Search Methods and Contrastive Supervision.}
Table~\ref{tab:app-color-search} compares seven search methods
with and without contrastive supervision.
Within each training configuration, all methods use the
same trained energy and 128 candidates with 500 updates.
NAG uses momentum coefficient $\mu=0.3$.
The Hamiltonian methods use three leapfrog steps and
persistent momentum with damping $0.9$.
PEM uses perturbation scale $\sigma=0.1$.
Equal update counts do not imply equal function-evaluation
counts across these methods.

With contrastive supervision, every evaluated EMS search
method achieves fewer mean conflicts than DiffEBM with PEM.
ULA performs best, reducing the mean conflict count from
24.23 to 3.45. Removing contrastive supervision increases
ULA's mean to 21.98. Several methods remain competitive
without contrastive supervision, but combining it with
gradient matching substantially improves ULA's performance.

\begin{table}[h]
    \centering
    \begin{minipage}[t]{0.47\linewidth}
        \centering
        \vspace{0pt}
        \small
        \setlength{\tabcolsep}{7pt}
        \begin{tabular}{lcc}
            \toprule
            Method
            & \shortstack{Without CL\\$\beta=0$}
            & \shortstack{With CL\\$\beta=1$} \\
            \midrule
            GD   & 23.40 & 9.15 \\
            NAG  & 24.45 & 8.40 \\
            ULA  & 21.98 & \textbf{3.45} \\
            MALA & 22.43 & 4.93 \\
            UHMC & 20.38 & 4.95 \\
            HMC  & \textbf{19.08} & 4.78 \\
            PEM  & 25.45 & 7.78 \\
            \bottomrule
        \end{tabular}
        \vspace{5pt}
        \caption{\textbf{Search and contrastive ablations.}
        Mean conflicts across eight graph distributions
        (lower is better). Both configurations use
        $\lambda=4$, linear target decay, 128 candidates,
        and 500 updates. DiffEBM with PEM obtains 24.23.}
        \label{tab:app-color-search}
    \end{minipage}
    \hfill
    \begin{minipage}[t]{0.50\linewidth}
        \centering
        \vspace{0pt}
        \small
        \setlength{\tabcolsep}{4pt}
        \begin{tabular}{rrrr}
            \toprule
            \multicolumn{2}{c}{Step sweep}
            & \multicolumn{2}{c}{Candidate sweep} \\
            \cmidrule(lr){1-2}
            \cmidrule(lr){3-4}
            Updates & Conflicts & Candidates & Conflicts \\
            \midrule
            100 & 4.95 & 8     & 4.20 \\
            200 & 3.98 & 64    & 3.53 \\
            300 & 3.78 & 128   & 3.45 \\
            400 & 3.50 & 512   & \textbf{3.23} \\
            500 & \textbf{3.45}
                & 1,024 & \textbf{3.23} \\
            \bottomrule
        \end{tabular}
        \vspace{5pt}
        \caption{\textbf{Inference budget ablations.}
        Mean conflicts using ULA with $\lambda=4$,
        $\beta=1$, and linear target decay.
        The step sweep fixes 128 candidates. The
        candidate sweep fixes 500 updates.
        Both use step size $10^{-2}$ and EMA weights.}
        \label{tab:app-color-budget}
    \end{minipage}
    \vspace{-20pt}
\end{table}

\paragraph{Inference Budget.}
Table~\ref{tab:app-color-budget} varies refinement steps
and candidate count separately.
At 128 candidates, increasing refinement from 100 to
500 updates reduces mean conflicts from 4.95 to 3.45.
With 500 updates, eight candidates already achieve 4.20
mean conflicts, compared with 24.23 for DiffEBM using
128 candidates. Increasing EMS from 128 to 512 candidates
provides a smaller improvement, from 3.45 to 3.23, with
no further reduction in the aggregate mean at 1,024
candidates.

\paragraph{Target Scale and Contrastive Weight.}
We separately vary $\lambda$ and $\beta$
(Table~\ref{tab:app-color-objective}).
These sweeps use 300 refinement updates, rather than the
500 updates of the main configuration.
All tested values achieve fewer mean conflicts than
DiffEBM's 24.23. Within the tested target scales,
$\lambda=4$ performs best. At this scale, increasing
$\beta$ from 0.1 to 1 reduces mean conflicts from
4.85 to 3.78. These results demonstrate sensitivity to
the training objective while showing that the advantage
is not confined to a single tested setting.

\paragraph{Target Decay.}
We also compare decay functions
$c(\gamma)=(1-\gamma)^q$ while holding
$\lambda=4$ and $\beta=1$ fixed.
All tested functions vanish at the clean-solution endpoint,
but their performance differs substantially.
Linear decay achieves 3.45 mean conflicts, compared with
16.95--37.95 for the tested alternatives
(Table~\ref{tab:app-color-objective}).
Thus, vanishing at clean samples alone does not determine
the quality of the learned search landscape.

\paragraph{EMA Weights.}
Under the main ULA evaluation settings, using EMA weights
reduces mean conflicts from 3.78 to 3.45.
We therefore use EMA weights for the main graph coloring
results. This choice is task specific, as detailed in the
other experiment subsections.

\begin{table}[h]
    \centering
    \small
    \setlength{\tabcolsep}{9pt}
    \begin{tabular}{cccccc}
        \toprule
        \multicolumn{2}{c}{Target scale}
        & \multicolumn{2}{c}{Contrastive weight}
        & \multicolumn{2}{c}{Target decay} \\
        \cmidrule(lr){1-2}
        \cmidrule(lr){3-4}
        \cmidrule(lr){5-6}
        $\lambda$ & Conflicts
        & $\beta$ & Conflicts
        & $q$ & Conflicts \\
        \midrule
        1 & 17.73
          & 0.1 & 4.85
          & 8 & 27.68 \\
        4 & \textbf{4.53}
          & 0.5 & 4.53
          & 3 & 37.95 \\
        8 & 11.03
          & 1 & \textbf{3.78}
          & 1 & \textbf{3.45} \\
        -- & --
           & -- & --
           & $1/3$ & 16.95 \\
        -- & --
           & -- & --
           & $1/8$ & 23.18 \\
        \bottomrule
    \end{tabular}
    \vspace{5pt}
    \caption{\textbf{Graph coloring training objective ablations.}
    Mean conflicts across eight graph distributions (lower is better).
    All evaluations use ULA, 128 candidates, step size $10^{-2}$,
    and EMA weights.
    The $\lambda$ sweep fixes $\beta=0.5$.
    The $\beta$ sweep fixes $\lambda=4$.
    Both use 300 updates and linear target decay.
    The decay sweep uses $c(\gamma)=(1-\gamma)^q$,
    $\lambda=4$, $\beta=1$, and 500 updates.}
    \label{tab:app-color-objective}
    \vspace{-15pt}
\end{table}

\subsection{N-Queens}
\label{app:queens}

\paragraph{Data and Representation.}
Following \citet{oarga-ebm}, EMS learns from local configurations
extracted from valid N-Queens boards. Each training example is
an $N$-dimensional binary occupancy vector containing one queen.
Our data loader extracts both rows and columns from the supplied
training solutions and samples 20,000 local examples with
replacement per epoch.

We train separate models for 8-, 9-, and 10-Queens because the
local input dimension depends on board size. These experiments
evaluate composition from local structures into complete boards
within each size, rather than transfer of a single trained model
to larger boards.

\paragraph{Model and Training.}
Each model uses a residual MLP with embedding width 128,
three residual blocks, MLP ratio 2, and scalar output before
the energy transformation described in
Appendix~\ref{app:energy-training}.
We train for 2,040 epochs with batch size 2,048 using AdamW,
learning rate $10^{-4}$, and weight decay $0.01$.
The main configuration uses $\lambda=16$, $\beta=0.5$,
and linear target decay $c(\gamma)=(1-\gamma)$.
We save and evaluate the checkpoint with the lowest training loss.

\paragraph{Contrastive Negatives.}
For each positive local configuration, we construct one
negative by choosing uniformly among three perturbations:
adding occupancy sampled from $\mathcal{U}(0.5,1)$ to an
unoccupied coordinate, subtracting an amount sampled from
$\mathcal{U}(0.5,1)$ from the occupied coordinate, or setting
all coordinates to zero.
These perturbations introduce additional occupancy or remove
part or all of the existing queen's occupancy.
The positive and negative share the same interpolation
coefficient and Gaussian noise when constructing the losses.

\paragraph{Composition and Decoding.}
Each candidate is a continuous $N\times N$ board.
We extract all rows, columns, and diagonals in both directions,
padding shorter diagonals with zeros to length $N$.
The search objective sums their learned energies, with each
local term scaled by $1/4$, following the evaluation
implementation.

The added padding stays fixed during search. Only actual board
cells are updated. There is, however, a mismatch between training
and how we use the energy for diagonals. Rows and columns must
contain exactly one queen, but a valid diagonal can be empty.
Because training uses empty configurations as negatives, the
shared energy can also penalize valid empty diagonals. Fixed
padding does not remove this mismatch. We therefore use the
composed energy as a guide for search, rather than an exact
encoding of the rules. The decoding procedure below checks
that the selected queens do not attack one another.

\looseness=-1
Candidates are initialized independently from Gaussian noise
and refined without coordinate clipping.
After selecting the candidate with the lowest composed energy,
we rank its cells by continuous values and consider
the top $N$ cells in descending order.
A queen is retained only if its placement introduces no row,
column, or diagonal conflict with previously retained queens.
Cells outside the top $N$ are not considered.
A decoded board is counted as correct if it contains $N$
mutually non-attacking queens.

We report the number of correct boards out of 100 independently
initialized search trials and the average number of retained
queens, denoted Size.
These are repeated searches for a fixed board size, rather
than 100 distinct problem specifications.

\paragraph{Main Evaluation.}
The main 8-Queens comparison uses GD with 128 candidates,
20 refinement steps, and step size $0.1$.
This configuration solves all 100 trials.
Baseline results are reproduced from \citet{oarga-ebm}.
DiffEBM solves 97 trials using 1,024 candidates.
Appendix~\ref{app:inference-budget} gives the corresponding
evaluation counts.

\paragraph{Search Methods.} Table~\ref{tab:app-queens-search} compares search methods
using 1,024 candidates for each board size.
The 8-Queens configuration uses 20 updates with step size
$0.1$, 9-Queens uses 100 updates with step size $0.01$,
and 10-Queens uses 700 updates with step size $0.01$.
All use $\lambda=16$, $\beta=0.5$.

NAG uses momentum coefficient $\mu=0.3$.
UHMC and HMC use three leapfrog steps and persistent
momentum with damping $0.9$.
PEM uses perturbation scale $\sigma=0.1$.
Within each board size, the methods use the same trained
energy and refinement step budget, although their numbers
of model evaluations can differ.

\begin{table}[h]
    \vspace{-5pt}
    \centering
    \small
    \setlength{\tabcolsep}{8pt}
    \begin{tabular}{lcccccc}
        \toprule
        & \multicolumn{2}{c}{8-Queens}
        & \multicolumn{2}{c}{9-Queens}
        & \multicolumn{2}{c}{10-Queens} \\
        \cmidrule(lr){2-3}
        \cmidrule(lr){4-5}
        \cmidrule(lr){6-7}
        Method
        & Correct & Size
        & Correct & Size
        & Correct & Size \\
        \midrule
        GD
        & \textbf{100} & \textbf{8.00}
        & \textbf{100} & \textbf{9.00}
        & 99 & 9.99 \\
        NAG
        & 97 & 7.97
        & \textbf{100} & \textbf{9.00}
        & \textbf{100} & \textbf{10.00} \\
        ULA
        & 0 & 3.72
        & 0 & 5.14
        & 0 & 5.48 \\
        MALA
        & 0 & 3.84
        & 0 & 5.31
        & 0 & 5.78 \\
        UHMC
        & 0 & 4.11
        & 0 & 5.32
        & 0 & 5.57 \\
        HMC
        & 4 & 6.20
        & 0 & 5.39
        & 0 & 5.86 \\
        PEM
        & 48 & 7.45
        & 30 & 8.13
        & 26 & 9.06 \\
        \bottomrule
    \end{tabular}
    \vspace{5pt}
    \caption{\textbf{N-Queens search method ablations.}
    Correct counts valid boards out of 100 trials.
    Size is the average number of retained non-attacking queens.
    All methods use 1,024 candidates.
    The 8-, 9-, and 10-Queens configurations use
    20, 100, and 700 updates, respectively.
    Models are trained separately for each board size.}
    \label{tab:app-queens-search}
    \vspace{-15pt}
\end{table}

GD and NAG achieve the highest success rates under these
settings. ULA, MALA, and UHMC produce no complete solutions,
while PEM achieves intermediate success.
The differences show that compatibility with a trained
energy does not imply comparable search performance.

\paragraph{Training Objective.}
Table~\ref{tab:app-queens-objective} varies the contrastive
weight and target scale for 8-Queens.
Both sweeps use GD with 128 candidates, 20 updates,
and step size $0.1$.
At $\lambda=16$, removing contrastive supervision reduces
success from 100 to 77 trials, while increasing its weight
from $\beta=0.5$ to $\beta=1$ reduces success to 91.
With $\beta=0.5$, target scales of 12 and 16 both achieve
100 successful trials, compared with 81 at $\lambda=8$.
Thus, contrastive supervision helps under these settings,
but increasing its weight does not necessarily improve
performance.

\begin{table}[htbp]
    \centering
    \begin{minipage}[t]{0.46\linewidth}
        \centering
        \vspace{0pt}
        \small
        \renewcommand{\arraystretch}{1.1}
        \setlength{\tabcolsep}{7pt}
        \begin{tabular}{lcc}
            \toprule
            \multicolumn{3}{c}{Objective sweeps} \\
            \cmidrule(lr){1-3}
            Parameter & Value & Correct \\
            \midrule
            CL weight $\beta$ & 0   & 77 \\
                              & 0.5 & \textbf{100} \\
                              & 1   & 91 \\
            Target scale $\lambda$ & 8  & 81 \\
                                   & 12 & \textbf{100} \\
                                   & 16 & \textbf{100} \\
            \bottomrule
        \end{tabular}

        \captionsetup{skip=6pt}
        \caption{\textbf{8-Queens objective ablations.}
        Correct boards out of 100 trials using GD,
        128 candidates, 20 updates, and step size $0.1$.
        The $\beta$ sweep fixes $\lambda=16$.
        The $\lambda$ sweep fixes $\beta=0.5$.}
        \label{tab:app-queens-objective}
    \end{minipage}
    \hfill
    \begin{minipage}[t]{0.50\linewidth}
        \centering
        \vspace{0pt}
        \small
        \renewcommand{\arraystretch}{1.1}
        \setlength{\tabcolsep}{5pt}
        \begin{tabular}{rrrr}
            \toprule
            \multicolumn{2}{c}{Candidate sweep}
            & \multicolumn{2}{c}{Step sweep} \\
            \cmidrule(lr){1-2}
            \cmidrule(lr){3-4}
            Candidates & Correct
            & Updates & Correct \\
            \midrule
            1   & 2  & 1  & 0 \\
            8   & 17 & 5  & 2 \\
            16  & 42 & 10 & 38 \\
            32  & 67 & 15 & 89 \\
            64  & 89 & 20 & \textbf{100} \\
            128 & \textbf{100} & -- & -- \\
            \bottomrule
        \end{tabular}

        \captionsetup{skip=6pt}
        \caption{\textbf{8-Queens inference ablations.}
        Correct boards out of 100 trials using GD,
        $\lambda=16$, $\beta=0.5$, and step size $0.1$.
        The candidate sweep fixes 20 updates.
        The step sweep fixes 128 candidates.}
        \label{tab:app-queens-budget}
    \end{minipage}
    \vspace{-15pt}
\end{table}

\paragraph{Inference Budget.}
Table~\ref{tab:app-queens-budget} varies candidate count
and refinement steps separately under the main 8-Queens
GD configuration.
With 20 updates, increasing the candidate count from
one to 128 raises success from 2 to 100 trials.
With 128 candidates, increasing refinement from one
to 20 updates raises success from 0 to 100 trials.

Figure~\ref{fig:queens-steps} reports a separate sweep
using the inference settings selected for 10-Queens
across all three separately trained models.
It therefore differs from the main 8-Queens configuration.
Under those shared settings, 8- and 9-Queens reach
100 successful trials at 100 updates, while 10-Queens
reaches this level at 300 updates.
These results characterize the observed search requirements
within each board size, rather than cross-size model
generalization.

\vspace{-3pt}
\subsection{3-SAT}
\vspace{-3pt}
\label{app:sat}

\paragraph{Data and Representation.}
Following \citet{oarga-ebm}, we evaluate on 100 satisfiable
formulas from the SATLIB \texttt{uf20-91} benchmark, each
containing 20 variables and 91 clauses \citep{satlib}.
Training uses individual clauses extracted from the supplied
training formulas and their satisfying assignments.
Each example contains three Boolean assignment values and
three binary indicators specifying which literals are negated,
giving a six-dimensional network input.
Training and validation use the corresponding clause-level
splits.

\paragraph{Model and Training.}
The energy network is a residual MLP with embedding width 128,
three residual blocks, MLP ratio 2, and scalar output before
the energy transformation described in
Appendix~\ref{app:energy-training}.
We train for 1,000 epochs with batch size 1,024 using AdamW,
learning rate $10^{-4}$, and no weight decay.
We select the checkpoint with the lowest validation loss
and evaluate its standard model weights rather than EMA weights.

The main three-seed comparison uses $\lambda=0.007$,
$\beta=0.5$, and linear target decay $c(\gamma)=(1-\gamma)$.
Unless otherwise stated, the separate single run ablations
below use $\lambda=0.005$ and $\beta=0.5$.
Their results should therefore be distinguished from the
main three-seed comparison.

\paragraph{Contrastive Negatives.}
For each satisfying clause assignment, we construct the
assignment that makes all three literals false.
Specifically, each positive literal receives variable value
zero, while each negated literal receives variable value one.
The literal negation indicators remain fixed.
We corrupt the positive and negative assignments using the
same interpolation coefficient and Gaussian noise.
EqM supervises gradients with respect to the three assignment
coordinates, while contrastive supervision ranks the positive
against its associated unsatisfying alternative.

\paragraph{Composition and Decoding.}
Each candidate contains one continuous value per variable.
For every clause, we gather its three variable values,
concatenate the literal-negation indicators, and evaluate
the local energy. Summing these energies over all clauses
defines the formula-level search objective.

Candidates are initialized independently from Gaussian noise.
We refine them without coordinate clipping during the updates,
then clamp their values to $[0,1]$ before final energy scoring.
The candidate with the lowest composed energy is selected
and rounded to a Boolean assignment.
We report both the number of completely solved formulas
and the percentage of satisfied clauses across the test set.

\paragraph{Main Comparison and Seed Variability.}
The main EMS configuration uses GD with 1,024 candidates,
100 refinement steps, and step size $0.1$.
Table~\ref{tab:app-sat-seeds} reports results for seeds
0, 13, and 42.
EMS solves $64.7\pm0.3$ formulas and satisfies
$99.41\pm0.03\%$ of clauses, where uncertainties are
standard errors across the three seeds, computed as the
sample standard deviation divided by $\sqrt{3}$.

The pretrained DiffEBM baseline solves 57 formulas and
satisfies 99.51\% of clauses \citep{oarga-ebm}.
Thus, EMS solves more complete formulas in this comparison,
while DiffEBM satisfies a slightly higher fraction of clauses.
These results are limited to the evaluated 100-formula test set.

DiffEBM reports 91 solved formulas with additional
full-formula fine-tuning.
The released code does not include that fine-tuning procedure,
so we do not report a matched fine-tuning comparison.
Our exploratory attempts to adapt formula-level fine-tuning
did not yield an improvement and do not establish equivalence
to the baseline's training procedure.

\paragraph{Search Methods.}
Table~\ref{tab:app-sat-search} compares seven search methods
under the separate $\lambda=0.005$ configuration.
All use the same trained energy, 1,024 candidates,
100 updates, and step size $0.1$.
NAG uses momentum coefficient $\mu=0.3$.
UHMC and HMC use three leapfrog steps and persistent momentum
with damping $0.9$.
PEM uses perturbation scale $\sigma=0.1$.

GD and NAG each solve 60 formulas under these settings.
PEM solves 40, while the other evaluated methods solve fewer
complete formulas despite satisfying most clauses.
These results support deterministic refinement for this
configuration, without implying that the same ordering
holds across tasks or search budgets.

\begin{table}[htbp]
    \centering
    \begin{minipage}[t]{0.48\linewidth}
        \centering
        \vspace{0pt}
        \small
        \setlength{\tabcolsep}{6pt}
        \begin{tabular}{lcc}
            \toprule
            Seed & Correct & Clauses (\%) \\
            \midrule
            0  & 64 & 99.37 \\
            13 & 65 & 99.40 \\
            42 & 65 & 99.47 \\
            \midrule
            Mean $\pm$ SE
            & $64.7\pm0.3$
            & $99.41\pm0.03$ \\
            \bottomrule
        \end{tabular}

        \captionsetup{skip=6pt}
        \caption{\textbf{3-SAT results across seeds.}
        Correct counts solved formulas out of 100.
        Clauses denotes the percentage of satisfied clauses.
        All runs use $\lambda=0.007$, $\beta=0.5$,
        GD, 1,024 candidates, and 100 updates.}
        \label{tab:app-sat-seeds}
    \end{minipage}
    \hfill
    \begin{minipage}[t]{0.48\linewidth}
        \centering
        \vspace{0pt}
        \small
        \setlength{\tabcolsep}{12pt}
        \begin{tabular}{cc}
            \toprule
            $\beta$ & Correct \\
            \midrule
            0   & 0 \\
            0.1 & 52 \\
            0.5 & \textbf{60} \\
            1   & 54 \\
            2   & 40 \\
            \bottomrule
        \end{tabular}

        \captionsetup{skip=6pt}
        \caption{\textbf{3-SAT contrastive weight ablation.}
        Solved formulas out of 100 using GD,
        $\lambda=0.005$, 1,024 candidates,
        100 updates, step size $0.1$,
        and no weight decay.}
        \label{tab:app-sat-cl}
    \end{minipage}
    \vspace{-20pt}
\end{table}

\paragraph{Training Objective.}
Table~\ref{tab:app-sat-scale} varies the EqM target scale
while fixing $\beta=0.5$.
Performance is sensitive to this scale: $\lambda=1$
solves four formulas, whereas the tested values from
0.001 to 0.05 solve between 52 and 60.
The $\lambda=0.007$ entry belongs to this earlier
single run sweep and is distinct from the three-seed
result in Table~\ref{tab:app-sat-seeds}.

Table~\ref{tab:app-sat-cl} varies the contrastive weight
at $\lambda=0.005$.
Removing contrastive supervision reduces success from
60 to zero solved formulas and lowers clause satisfaction
from 99.38\% to 89.26\%.
A moderate weight of $\beta=0.5$ performs best among
the tested values. Increasing the weight to 1 or 2
reduces complete solution accuracy.
Under these settings, gradient matching alone is
insufficient for successful formula-level search.

\begin{table}[htbp]
    \centering
    \begin{minipage}[t]{0.48\linewidth}
        \centering
        \vspace{0pt}
        \small
        \setlength{\tabcolsep}{8pt}
        \begin{tabular}{ccc}
            \toprule
            $\lambda$ & Correct & Clauses (\%) \\
            \midrule
            1     & 4  & 96.71 \\
            0.5   & 8  & 97.82 \\
            0.1   & 45 & 99.21 \\
            0.05  & 56 & 99.37 \\
            0.01  & 57 & 99.29 \\
            0.007 & 56 & 99.32 \\
            0.005 & \textbf{60} & \textbf{99.38} \\
            0.003 & 57 & 99.31 \\
            0.001 & 52 & 99.18 \\
            \bottomrule
        \end{tabular}

        \captionsetup{skip=6pt}
        \caption{\textbf{3-SAT target scale ablation.}
        Single-run results using GD, $\beta=0.5$,
        1,024 candidates, 100 updates,
        step size $0.1$, and no weight decay.}
        \label{tab:app-sat-scale}
    \end{minipage}
    \hfill
    \begin{minipage}[t]{0.48\linewidth}
        \centering
        \vspace{0pt}
        \small
        \setlength{\tabcolsep}{8pt}
        \begin{tabular}{lcc}
            \toprule
            Method & Correct & Clauses (\%) \\
            \midrule
            GD   & \textbf{60} & \textbf{99.38} \\
            NAG  & \textbf{60} & 99.33 \\
            ULA  & 12 & 97.77 \\
            MALA & 14 & 97.79 \\
            UHMC & 0  & 96.96 \\
            HMC  & 2  & 97.07 \\
            PEM  & 40 & 99.00 \\
            \bottomrule
        \end{tabular}

        \captionsetup{skip=6pt}
        \caption{\textbf{3-SAT search method ablation.}
        Single-run results with $\lambda=0.005$,
        $\beta=0.5$, 1,024 candidates,
        100 updates, and step size $0.1$. Deterministic search methods greatly outperform the stochastic methods with the exception of PEM.}
        \label{tab:app-sat-search}
    \end{minipage}
    \vspace{-15pt}
\end{table}

\paragraph{Inference Budget.}
Table~\ref{tab:app-sat-budget} varies candidate count
and refinement steps separately.
With 100 updates, increasing the candidate count from
one to 512 raises success from 7 to 61 formulas.
Larger populations provide little further improvement
in this sweep.

With 512 candidates, increasing refinement from
20 to 100 updates raises success from 34 to 61 formulas.
At 120 updates, success is 60, showing that additional
refinement does not guarantee a monotonic improvement
in decoded solution quality.
Both sweeps use the separate $\lambda=0.005$ configuration.
Appendix~\ref{app:inference-budget} reports the model
evaluation counts for the main comparison.

\begin{table}[h]
    \centering
    \small
    \setlength{\tabcolsep}{8pt}
    \begin{tabular}{rrrrrr}
        \toprule
        \multicolumn{3}{c}{Candidate-count sweep}
        & \multicolumn{3}{c}{Refinement-step sweep} \\
        \cmidrule(lr){1-3}
        \cmidrule(lr){4-6}
        Candidates & Correct & Clauses (\%)
        & Updates & Correct & Clauses (\%) \\
        \midrule
        1     & 7  & 97.03
              & 20  & 34 & 98.76 \\
        128   & 52 & 99.11
              & 40  & 51 & 99.20 \\
        256   & 53 & 99.26
              & 60  & 57 & 99.27 \\
        512   & \textbf{61} & \textbf{99.41}
              & 80  & 58 & 99.36 \\
        1,024 & 60 & 99.38
              & 100 & \textbf{61} & \textbf{99.41} \\
        2,048 & \textbf{61} & 99.38
              & 120 & 60 & 99.40 \\
        \bottomrule
    \end{tabular}
    \vspace{5pt}
    \caption{\textbf{3-SAT inference budget ablations.}
    Both sweeps use GD, $\lambda=0.005$, $\beta=0.5$,
    step size $0.1$, and no weight decay.
    The candidate-count sweep fixes 100 updates.
    The refinement-step sweep fixes 512 candidates.
    Results are from single runs.}
    \label{tab:app-sat-budget}
    \vspace{-5pt}
\end{table}

\subsection{Crossword Puzzles}
\vspace{-10pt}
\label{app:crosswords}

\paragraph{Data and Representation.}
We evaluate on 20 puzzles from the Mini Crosswords benchmark
\citep{yao-tot}, following the split and representations provided
by \citet{oarga-ebm}.
Each puzzle is a $5\times5$ grid containing five across
and five down entries.
Letter accuracy measures correctness across all 500 grid cells
(25 per puzzle), while word accuracy measures correctness
across all 200 word entries (10 per puzzle).

Training uses individual five letter answers paired with
precomputed clue embeddings.
Each answer is represented by five one-hot vectors over
the 26-letter alphabet, giving 130 assignment coordinates.
These are concatenated with a 1,536-dimensional clue embedding
to form a 1,666-dimensional network input.
The clue embeddings remain fixed during training and search.

\paragraph{Model and Training.}
The energy network is a residual MLP with embedding width
1,024, three residual blocks, MLP ratio 1, and output dimension
1,666 before the energy transformation described in
Appendix~\ref{app:energy-training}.
We train for 1,500 epochs with batch size 2,048 using AdamW,
learning rate $10^{-4}$, and weight decay $0.8$.
The main configuration uses target scale $\lambda=8$.
We select the checkpoint with the lowest validation loss
and evaluate its standard model weights rather than EMA weights.

Unlike the other reasoning configurations, crossword training
uses EqM without contrastive supervision, corresponding to
$\beta=0$.
The objective supervises energy gradients with respect to
the corrupted answer representation, conditioned on the
unchanged clue embedding.

\paragraph{Composition and Decoding.}
Each candidate is a continuous tensor in
$\mathbb{R}^{5\times5\times26}$.
We extract its five rows and five columns, concatenate each
entry with its clue embedding, and evaluate the corresponding
word-level energy.
The composed objective sums these ten energies with a
factor of $1/2$ applied to each local term.
Across and down entries share the same grid variables,
so refinement jointly updates intersecting words.

The main configuration initializes one candidate from Gaussian
noise and applies 500 GD updates with step size $0.1$
and no step-size decay.
Candidate values are not clipped during refinement.
Before final scoring, values are clamped to $[-1,1]$.
When multiple candidates are used, we select the candidate
with the lowest composed energy.
Each cell is decoded by taking the argmax over its
26 letter coordinates.

\paragraph{Baselines and Reporting.}
We reproduce the reported IO, CoT, ToT, and DiffEBM results
from prior work \citep{yao-tot,oarga-ebm}.
EMS matches DiffEBM's 80.4\% letter accuracy and achieves
51.0\% word accuracy, compared with 50.5\% for DiffEBM.
ToT obtains lower letter accuracy but higher word accuracy,
at 78.0\% and 60.0\%, respectively.
EMS uses one candidate in the main comparison, whereas
DiffEBM uses 1,024.
Appendix~\ref{app:inference-budget} reports their evaluation
budgets.

The ablations below report individual evaluation runs,
rather than means across training seeds.
The separate training sweeps should not be interpreted
as repeated measurements of the main configuration.

\paragraph{Search Methods.}
Table~\ref{tab:app-crossword-search} reports the numerical results underlying the main-paper search-method comparison. All methods use the same trained energy, one candidate, 500 updates, and step size $0.1$. NAG uses momentum coefficient $\mu=0.3$. UHMC and HMC use three leapfrog steps and persistent momentum with damping $0.9$. PEM uses perturbation scale $\sigma=0.1$.

The original evaluation carries NAG velocity and persistent UHMC/HMC momentum between puzzles, as detailed in Appendix~\ref{app:search-methods}. These entries therefore describe that evaluation procedure rather than independently initialized sampler runs for each puzzle. The main GD results are unaffected.

GD achieves the highest reported word accuracy, while PEM obtains similar letter accuracy. With one candidate, PEM's resampling is trivial, so this configuration evaluates noisy gradient refinement rather than population selection. ULA and MALA perform poorly under these settings.

\paragraph{Training Duration.}
Table~\ref{tab:app-crossword-epochs} reports a separate
training duration sweep.
Word accuracy increases from 27.5\% at 250 epochs to
51.0\% at 1,500 epochs, with fluctuations between settings.
Longer training does not consistently improve both metrics:
the 2,000 epoch configuration obtains slightly higher
letter accuracy but lower word accuracy than the
1,500 epoch configuration.

\begin{table}[htbp]
    \centering
    \begin{minipage}[t]{0.48\linewidth}
        \centering
        \vspace{0pt}
        \small
        \setlength{\tabcolsep}{8pt}
        \begin{tabular}{lcc}
            \toprule
            Method & Letter (\%) & Word (\%) \\
            \midrule
            GD   & \textbf{80.40} & \textbf{51.00} \\
            NAG  & 79.40 & 46.00 \\
            ULA  & 23.40 & 0.50 \\
            MALA & 26.00 & 0.00 \\
            UHMC & 52.20 & 8.50 \\
            HMC  & 75.80 & 41.50 \\
            PEM  & 80.20 & 49.00 \\
            \bottomrule
        \end{tabular}
        \captionsetup{skip=6pt}
        \caption{\textbf{Crossword search method ablation.}
        All methods use one candidate, 500 updates, step size $0.1$, and the same trained energy. Deterministic samplers outperform most of the stochastic ones, with PEM being the exception .Results use the original implementations described in Appendix~\ref{app:search-methods}.}
        \label{tab:app-crossword-search}
    \end{minipage}
    \hfill
    \begin{minipage}[t]{0.48\linewidth}
        \centering
        \vspace{0pt}
        \small
        \setlength{\tabcolsep}{8pt}
        \begin{tabular}{rcc}
            \toprule
            Epochs & Letter (\%) & Word (\%) \\
            \midrule
            250   & 62.60 & 27.50 \\
            500   & 75.80 & 44.00 \\
            750   & 79.00 & 48.50 \\
            1,000 & 79.00 & 48.50 \\
            1,250 & 77.60 & 48.00 \\
            1,500 & 79.20 & \textbf{51.00} \\
            1,750 & 79.00 & 49.50 \\
            2,000 & \textbf{79.40} & 50.50 \\
            \bottomrule
        \end{tabular}
        \captionsetup{skip=6pt}
        \caption{\textbf{Crossword training duration ablation.}
        A separate sweep using GD, one candidate,
        500 updates, step size $0.1$, $\lambda=8$,
        weight decay $0.8$, and standard model weights.}
        \label{tab:app-crossword-epochs}
    \end{minipage}
    \vspace{-20pt}
\end{table}

\paragraph{Inference Budget.}
Table~\ref{tab:app-crossword-budget} varies candidate count
and refinement steps separately.
With 500 updates, increasing the candidate count from
one to 1,024 changes letter accuracy from 80.4\% to
80.8\%, while word accuracy decreases from 51.0\% to 50.5\%.
With 512 candidates, both 100 and 500 updates achieve
81.0\% letter accuracy and 50.5\% word accuracy.
Thus, additional candidates or updates provide limited
benefit under these settings.
The 100 update result uses 512 candidates and should not
be interpreted as a one-candidate result.

\begin{table}[htbp]
    \centering
    \small
    \setlength{\tabcolsep}{8pt}
    \begin{tabular}{rccrcc}
        \toprule
        \multicolumn{3}{c}{Candidate-count sweep}
        & \multicolumn{3}{c}{Refinement-step sweep} \\
        \cmidrule(lr){1-3}
        \cmidrule(lr){4-6}
        Candidates & Letter (\%) & Word (\%)
        & Updates & Letter (\%) & Word (\%) \\
        \midrule
        1     & 80.40 & \textbf{51.00}
              & 100   & \textbf{81.00} & \textbf{50.50} \\
        128   & \textbf{81.00} & 50.00
              & 200   & 80.80 & 50.00 \\
        512   & \textbf{81.00} & 50.50
              & 300   & 80.80 & 50.00 \\
        1,024 & 80.80 & 50.50
              & 400   & \textbf{81.00} & \textbf{50.50} \\
        --    & -- & --
              & 500   & \textbf{81.00} & \textbf{50.50} \\
        --    & -- & --
              & 1,000 & 80.80 & 50.00 \\
        \bottomrule
    \end{tabular}
    \vspace{5pt}
    \caption{\textbf{Crossword inference budget ablations.}
    Both sweeps use GD, $\lambda=8$, step size $0.1$,
    standard model weights, and no step-size decay.
    The candidate-count sweep fixes 500 updates.
    The refinement-step sweep fixes 512 candidates.}
    \label{tab:app-crossword-budget}
    \vspace{-15pt}
\end{table}

\paragraph{Target Scale and Weight Decay.}
Table~\ref{tab:app-crossword-training} reports separate
target scale and weight decay sweeps.
Among the tested values, $\lambda=8$ and weight decay
$0.8$ achieve the highest letter and word accuracy
within their respective sweeps.
These results show that training settings affect the
quality of the learned objective even when the inference
procedure remains unchanged.

\begin{table}[htbp]
    \centering
    \small
    \setlength{\tabcolsep}{9pt}
    \begin{tabular}{cccrcc}
        \toprule
        \multicolumn{3}{c}{Target scale sweep}
        & \multicolumn{3}{c}{Weight decay sweep} \\
        \cmidrule(lr){1-3}
        \cmidrule(lr){4-6}
        $\lambda$ & Letter (\%) & Word (\%)
        & Weight decay & Letter (\%) & Word (\%) \\
        \midrule
        4  & 76.20 & 42.00
           & 0.6 & 77.60 & 44.50 \\
        8  & \textbf{79.20} & \textbf{51.00}
           & 0.7 & 77.40 & 45.00 \\
        12 & 77.40 & 47.00
           & 0.8 & \textbf{79.20} & \textbf{51.00} \\
        -- & -- & --
           & 0.9 & 77.80 & 45.50 \\
        -- & -- & --
           & 1.0 & 77.20 & 44.00 \\
        \bottomrule
    \end{tabular}
    \vspace{5pt}
    \caption{\textbf{Crossword training setting ablations.}
    Both sweeps use 1,500 training epochs and evaluate
    with GD, one candidate, 500 updates, step size $0.1$,
    and standard model weights.
    The target scale sweep fixes weight decay $0.8$.
    The weight decay sweep fixes $\lambda=8$.}
    \label{tab:app-crossword-training}
    \vspace{-15pt}
\end{table}

\paragraph{EMA and Step-Size Decay.}
In a separate evaluation with GD, 512 candidates,
100 updates, and initial step size $0.1$, standard
model weights achieve 81.0\% letter accuracy and
50.5\% word accuracy, compared with 44.4\% and 8.0\%
using EMA weights.
Applying step-size decay yields 80.8\% letter accuracy
and 50.0\% word accuracy.
The reported main configuration therefore uses
standard model weights and no step-size decay.

\paragraph{Qualitative Example.}
The main-paper refinement figure shows a selected test
puzzle evaluated with one candidate, 500 GD updates,
and step size $0.1$.
It recovers 23 of 25 letters and seven of ten complete words.
The two remaining letter errors affect three intersecting
entries, illustrating why high letter accuracy need not
translate into equally high word accuracy.
This selected example illustrates refinement behavior
rather than average benchmark performance.

\section{Planning Experiments}
\label{app:planning}
\vspace{-5pt}

\subsection{Shortest Path Finding}
\label{app:sp}

\paragraph{Data and Evaluation.}
We use the directed-graph shortest-path benchmark of
\citet{du-ired}. Each instance provides a graph, a start node,
and a goal node, and the model predicts a sequence of node
visits. We generate 100,000 graphs with 15 nodes and
start-to-goal distances of two to four edges, using 90,000
for training and reserving 10,000 for validation. We also
generate 10,000 graphs with 25 nodes and start-to-goal
distances of four to five edges. The larger-graph loader
uses the first 9,000 instances from this dataset, but none
are used for gradient-based training.

Reported results use the first 22 batches of 64 graphs
from each evaluation loader, totaling 1,408 graphs per size.
The prediction horizon is eight actions. Shorter target
sequences are padded by repeating their final node, and
one-hot assignments are scaled to $[-1,1]$.
We score only the first predicted action: it must follow
a valid directed edge and decrease the shortest-path
distance to the goal. This measures next-action accuracy
rather than successful execution of the complete trajectory.

\paragraph{Model and Training.}
EMS uses IRED's spatial-temporal graph convolutional backbone
with time conditioning removed. The network contains two
\texttt{NLMConv1DBlockV2} blocks with hidden width 64,
followed by a linear projection to one output per node
and prediction step. These outputs define the energy
$E_\theta(\mathbf{x},\mathbf{y})
=\frac{1}{2}\|\mathbf{z}_\theta(\mathbf{x},\mathbf{y})\|_2^2$.
The backbone supports variable numbers of nodes, so the
same trained model is evaluated on both graph sizes.

We train for 100,000 updates using batch size 512 and Adam
with learning rate $10^{-4}$, optimizer coefficients
$(0.9,0.99)$, and no weight decay. We clip the gradient
norm to 1.0. EMA weights use decay $0.995$, are updated
every ten training steps, and are used for evaluation.
The main objective uses $\lambda=1$, $\beta=0.5$,
and linear target decay $c(\gamma)=(1-\gamma)$.

We use the shortest-path loss weighting from IRED's
implementation: squared gradient errors receive weight
10 at target-path entries and 0.5 elsewhere, before
averaging over the batch and output coordinates.
For contrastive supervision, we replace the first action
in the target sequence with a uniformly sampled node and
leave the remaining actions unchanged. This alternative
is not explicitly checked for invalidity and can coincide
with the original action. The positive and negative use
the same Gaussian noise and interpolation coefficient
as the EqM example. A two-way cross-entropy loss over
their negative energies favors the positive.
Unlike the local training used in the compositional
reasoning tasks, this model learns an energy over
the complete predicted sequence.

\paragraph{Checkpoint Selection.}
We evaluate 15-node accuracy every 1,000 updates and
25-node accuracy every 10,000 updates.
The main results use the EMA checkpoint at 90,000 updates,
which achieves the highest 25-node accuracy among the
evaluated checkpoints of the main run.
The target-scale and contrastive-weight comparisons
likewise use each run's checkpoint with the highest
25-node accuracy. The larger-graph evaluation set is
therefore used for checkpoint selection and is not an
untouched test set. For reference, the final checkpoint
at 100,000 updates achieves 92.40\% accuracy on 15-node
graphs and 93.75\% on 25-node graphs.

\paragraph{Main Inference Configuration.}
We initialize one candidate from Gaussian noise and apply
55 GD updates with step size $0.05$. Each update proposes
a step along the negative energy gradient and retains
the previous candidate if the proposed energy is higher.
Candidates are not clamped during refinement.
We decode the first action by taking the argmax over
its node scores.

Each update requires two model forward evaluations:
one to obtain the energy and gradient, and one to check
the proposed candidate's energy. The main evaluation
therefore uses 110 forward evaluations per instance,
matching the reported IRED budget.
It achieves 93.18\% accuracy on 15-node graphs and
94.03\% on 25-node graphs. Baseline results are reproduced
from \citet{du-ired}. Full accounting appears in
Appendix~\ref{app:inference-budget}.

\paragraph{Training Objective Ablations.}
Tables~\ref{tab:abl-sp-scale} and~\ref{tab:abl-sp-nce}
compare target scales and contrastive weights.
Among the tested scales, $\lambda=1$ achieves the
highest accuracy on both graph sizes.
Removing contrastive supervision reduces accuracy to
84.52\% on 15-node graphs and 84.94\% on 25-node graphs.
Increasing $\beta$ from 0.5 to 1 slightly improves
15-node accuracy but lowers 25-node accuracy.
These runs use the training configuration above,
except that the $\lambda=4$ run stops at 85,000 updates.

\begin{table}[htbp]
    \centering
    \begin{minipage}[t]{0.48\linewidth}
        \centering
        \vspace{0pt}
        \small
        \setlength{\tabcolsep}{5pt}
        \begin{tabular}{rrrr}
            \toprule
            $\lambda$ & Update & Similar (\%) & Larger (\%) \\
            \midrule
            8   & 50k & 92.05 & 88.71 \\
            4   & 30k & 91.19 & 90.70 \\
            1   & 90k & \textbf{93.18} & \textbf{94.03} \\
            0.5 & 50k & 89.56 & 91.48 \\
            \bottomrule
        \end{tabular}

        \captionsetup{skip=6pt}
        \caption{\textbf{Shortest-path target-scale ablation.}
        First-action accuracy with $\beta=0.5$.
        Update identifies the checkpoint selected by
        25-node accuracy. Similar and Larger denote
        15-node and 25-node graphs.}
        \label{tab:abl-sp-scale}
    \end{minipage}%
    \hfill
    \begin{minipage}[t]{0.48\linewidth}
        \centering
        \vspace{0pt}
        \small
        \setlength{\tabcolsep}{5pt}
        \begin{tabular}{rrrr}
            \toprule
            $\beta$ & Update & Similar (\%) & Larger (\%) \\
            \midrule
            0   & 100k & 84.52 & 84.94 \\
            0.5 & 90k  & 93.18 & \textbf{94.03} \\
            1   & 50k  & \textbf{93.25} & 93.25 \\
            \bottomrule
        \end{tabular}

        \captionsetup{skip=6pt}
        \caption{\textbf{Shortest-path contrastive ablation.}
        First-action accuracy with $\lambda=1$.
        Each row uses the checkpoint selected by
        25-node accuracy, one candidate, and 55 GD updates.}
        \label{tab:abl-sp-nce}
    \end{minipage}
    \vspace{-20pt}
\end{table}

\paragraph{Search Methods.}
Table~\ref{tab:abl-sp-sampler} in the main paper compares
search methods on the same 90,000-update checkpoint,
using one candidate, 55 updates, and step size $0.05$.
NAG uses momentum 0.9. UHMC and HMC use four leapfrog
steps per update and draw fresh momentum at each update.
These comparisons hold the number of updates fixed,
rather than the number of model forward evaluations.

GD and NAG outperform the evaluated stochastic methods.
GD achieves 92.61\% accuracy on 15-node graphs and
93.32\% on 25-node graphs, while NAG achieves
93.54\% and 93.96\%, respectively.
These separate evaluations use initial-noise seed 0.
The main results use the initializations drawn during
training-time evaluation, which accounts for the
different GD results.

\paragraph{Inference Budget.}
Tables~\ref{tab:abl-sp-steps}
and~\ref{tab:abl-sp-particles} examine refinement steps
and candidate counts using the same 90,000-update
checkpoint. Doubling the number of GD updates from
55 to 110 improves accuracy from 92.61\% to 93.18\%
on 15-node graphs and from 93.32\% to 94.39\%
on 25-node graphs. Using a smaller step size with
substantially more updates does not exceed the
110-update result.

For the candidate sweep, we refine 32 independently
initialized candidates per graph and select the
lowest-energy candidate among the first $P$ for
each reported candidate count. Increasing $P$
from one to 32 raises 15-node accuracy from
91.26\% to 92.54\%, but 25-node accuracy is highest
with one candidate. Selecting lower-energy candidates
therefore does not consistently improve action
selection on larger graphs.

Both sweeps use initial-noise seed 0. The candidate
sweep reuses a common pool across candidate counts.
Drawing this pool changes the sequence of random
initializations relative to the single-candidate
step sweep, so their one-candidate results differ.
The separate inference script also scores each final
candidate, adding one forward evaluation per candidate
beyond the refinement count. Thus, its 55-update GD
runs use 111 evaluations per candidate, whereas the
main training-time evaluation uses 110.

\begin{table}[htbp]
    \centering
    \begin{minipage}[t]{0.49\linewidth}
        \centering
        \vspace{0pt}
        \small
        \setlength{\tabcolsep}{5pt}
        \begin{tabular}{rrrr}
            \toprule
            Updates & Step size & Similar (\%) & Larger (\%) \\
            \midrule
            55    & 0.05 & 92.61 & 93.32 \\
            110   & 0.05 & \textbf{93.18} & \textbf{94.39} \\
            275   & 0.01 & 92.19 & 93.18 \\
            550   & 0.01 & 93.04 & 93.75 \\
            1,100 & 0.01 & 92.90 & 93.61 \\
            \bottomrule
        \end{tabular}

        \captionsetup{skip=6pt}
        \caption{\textbf{Shortest-path refinement ablation.}
        First-action accuracy using GD with one candidate,
        $\lambda=1$, and $\beta=0.5$.
        Each update uses two model forward evaluations.
        Final scoring adds one.}
        \label{tab:abl-sp-steps}
    \end{minipage}%
    \hfill
    \begin{minipage}[t]{0.47\linewidth}
        \centering
        \vspace{0pt}
        \small
        \setlength{\tabcolsep}{7pt}
        \begin{tabular}{rrr}
            \toprule
            Candidates & Similar (\%) & Larger (\%) \\
            \midrule
            1  & 91.26 & \textbf{93.68} \\
            4  & 91.55 & 92.90 \\
            8  & 92.12 & 92.19 \\
            16 & 92.40 & 93.11 \\
            32 & \textbf{92.54} & 93.18 \\
            \bottomrule
        \end{tabular}

        \captionsetup{skip=6pt}
        \caption{\textbf{Shortest-path candidate-count ablation.}
        First-action accuracy after selecting the
        lowest-energy candidate. Each candidate uses
        55 GD updates with step size $0.05$.}
        \label{tab:abl-sp-particles}
    \end{minipage}
    \vspace{-15pt}
\end{table}

\paragraph{Qualitative Interpretation.}
Figure~\ref{fig:sp_mcmc_evolution} shows a selected
25-node example. The initial prediction selects a
nonexistent edge. An intermediate prediction follows
a valid edge from which the goal is unreachable,
while the final prediction selects a valid action
along a shortest path. The reference path is computed
from the graph and is not the model's complete
predicted trajectory. This example illustrates the
first-action metric rather than successful execution
of every predicted action.

\subsection{Maze Solving}
\label{app:maze}

\paragraph{Data and Evaluation.}
We evaluate long horizon planning on the Ghugare PointMaze
suite \citep{ghugare-rl}.
Given start and goal configurations, the planner generates
a fixed horizon waypoint trajectory that is executed with
a low level inverse-dynamics controller.
Success is determined by the environment's goal-reaching
predicate, with episodes allowing up to 1,000 environment
steps.
We report mean success over five random seeds on Medium
and Large mazes.

We train separate models using the corresponding trajectory
datasets, with prediction horizons of 528 waypoints for
Medium and 736 for Large.
These experiments learn from complete trajectories.
Short-segment training and trajectory stitching are
evaluated separately in Appendix~\ref{app:traj-stitching}.

\paragraph{Model and Training.}
EMS uses the one-dimensional U-Net backbone of Decision Diffuser \citep{ajay-generative}, retaining its time-embedding layers but fixing the timestep input to zero during training and inference. The energy is therefore time-independent, while the parameter count remains unchanged. The network has base channel width 96, channel multipliers $(1,2,4,8)$, residual blocks with kernel size 5 and Mish activations, and start--goal inpainting token dimension 32. Its output defines a scalar trajectory energy through the parameterization described in Appendix~\ref{app:energy-training}.

Training uses batch size 512, learning rate
$4\times10^{-4}$, and $5\times10^5$ training updates.
We maintain EMA weights with decay $0.995$ and use them
for evaluation.
The main configurations use $\lambda=0.5$ for Medium
and $\lambda=2$ for Large, with linear target decay
$c(\gamma)=(1-\gamma)$.
Both environments use EqM alone ($\beta=0$), without
contrastive supervision or construction of contrastive negatives.

\paragraph{Inference and Baseline.}
We compare against Decision Diffuser \citep{ajay-generative}, which generates trajectories through time-conditioned denoising without an explicit energy function. EMS instead refines trajectories on a time-independent energy landscape.

Both methods use one candidate. The main EMS configurations use 50 ULA updates on Medium and 75 GD updates on Large, compared with 512 denoising steps for Decision Diffuser. These correspond to 50 and 75 model forward evaluations for EMS versus 512 for DD, approximately 10.2$\times$ and 6.8$\times$ fewer, respectively. Counts refer to one plan-generation call and exclude controller evaluations. Appendix~\ref{app:inference-budget} provides the full accounting.

\paragraph{Quantitative Results.}
EMS achieves 33.67\% mean success on Medium and 8.86\%
on Large, compared with 30.00\% and 0.00\% for
Decision Diffuser, respectively
(Figure~\ref{fig:maze-success}).
Although EMS obtains higher mean success in both
environments, absolute success remains low on Large.
The separate ablations below examine the effects
of search method, target scale, and inference step size.

\paragraph{Search Methods.}
Table~\ref{tab:abl-maze-sampler} compares search methods
using $\lambda=0.5$ on Medium and $\lambda=2$ on Large.
ULA performs best on Medium, reaching 36.67\% success,
whereas GD performs best on Large at 8.57\%.
ULA+GD obtains 28.33\% and 2.86\%, respectively.
The preferred search method therefore differs between
environments, motivating task-specific search settings
within the shared energy-minimization formulation.

\paragraph{Inference Step Size.}
Table~\ref{tab:abl-maze-stepsize} varies the inference
step size using ULA+GD on Medium and GD on Large.
Medium achieves its highest observed success at
$\eta=0.0125$, while Large performs best at $\eta=0.1$.
Increasing the step size decreases Medium success
over the tested range but improves Large success.
These results show that the refinement step size
must be considered alongside the learned energy
and search method.

\begin{table}[htbp]
    \centering
    \begin{minipage}[t]{0.48\linewidth}
        \centering
        \vspace{0pt}
        \small
        \setlength{\tabcolsep}{9pt}
        \begin{tabular}{lcc}
            \toprule
            Method & Medium (\%) & Large (\%) \\
            \midrule
            GD     & 6.67 & \textbf{8.57} \\
            NAG    & 6.67 & 0.00 \\
            ULA    & \textbf{36.67} & 2.86 \\
            MALA   & 18.33 & 5.71 \\
            ULA+GD & 28.33 & 2.86 \\
            \bottomrule
        \end{tabular}

        \captionsetup{skip=6pt}
        \caption{\textbf{PointMaze search method ablation.}
        Success rates using $\lambda=0.5$ on Medium
        and $\lambda=2$ on Large.}
        \label{tab:abl-maze-sampler}
    \end{minipage}
    \hfill
    \begin{minipage}[t]{0.48\linewidth}
        \centering
        \vspace{0pt}
        \small
        \setlength{\tabcolsep}{9pt}
        \begin{tabular}{ccc}
            \toprule
            $\eta$ & Medium (\%) & Large (\%) \\
            \midrule
            0.0125 & \textbf{33.33} & -- \\
            0.025  & 31.67 & 5.71 \\
            0.05   & 28.33 & 8.57 \\
            0.10   & 16.67 & \textbf{10.00} \\
            \bottomrule
        \end{tabular}

        \captionsetup{skip=6pt}
        \caption{\textbf{PointMaze step size ablation.}
        Medium uses ULA+GD with $\lambda=0.5$.
        Large uses GD with $\lambda=2$.}
        \label{tab:abl-maze-stepsize}
    \end{minipage}
    \vspace{-15pt}
\end{table}

\paragraph{EqM Target Scale.}
Table~\ref{tab:abl-maze-lambda} varies the EqM target
gradient scale $\lambda$.
Medium performs best at $\lambda=0.5$, while Large
performs best at $\lambda=2$ among the tested values.
Together with the search method and step size ablations,
these results show that a shared training objective
does not eliminate the need to tune training and
inference settings for each environment.

\begin{table}[htbp]
    \centering
    \small
    \setlength{\tabcolsep}{14pt}
    \begin{tabular}{ccc}
        \toprule
        $\lambda$ & Medium (\%) & Large (\%) \\
        \midrule
        0.5 & \textbf{28.33} & 0.00 \\
        1.0 & 5.00 & 0.00 \\
        2.0 & 8.33 & \textbf{2.86} \\
        \bottomrule
    \end{tabular}

    \captionsetup{skip=6pt}
    \caption{\textbf{PointMaze target scale ablation.}
    Success rates as the EqM target gradient scale varies.}
    \label{tab:abl-maze-lambda}
    \vspace{-20pt}
\end{table}

\paragraph{Qualitative Illustration.}
Figure~\ref{fig:maze_rollouts} schematically illustrates
how candidate waypoints are refined toward a
start-to-goal trajectory.
The learned trajectory energy guides the updates,
while the start and goal specify the planning problem.
The low success rate on Large indicates that this
refinement procedure still struggles with the longer
and more constrained trajectories in that environment.

\paragraph{Discussion.}
We compare against Decision Diffuser to study energy minimization versus diffusion when generating a complete trajectory with a single model. EMS improves over DD in this setting, but its success rates remain below those reported by stronger planners such as GSC and CompDiffuser \citep{luo-stitching}, which use compositional planning or trajectory stitching. This comparison therefore evaluates full-trajectory generation rather than establishing state-of-the-art maze-solving performance.

\subsection{Trajectory Stitching}
\label{app:traj-stitching}

\paragraph{Data and Evaluation.}
We evaluate trajectory stitching on OGBench PointMaze
\texttt{stitch} using the CompDiffuser pipeline
\citep{luo-stitching}. CompDiffuser is a diffusion planner
rather than an explicit energy-based model. EMS instead
learns energies over short trajectory segments, refines
them conditioned on neighboring overlaps, and stitches
them into a complete plan. This procedure does not jointly
minimize a sum of segment energies.

We use the corresponding OGBench training datasets and
the evaluation problems distributed with CompDiffuser.
Training uses XY positions normalized to $[-1,1]$ using
the training-set coordinate limits. Episodes are
left-padded to 264 observations by repeating their first
position, and training windows contain 160 waypoints.
Neighboring segments overlap by 56 waypoints.

Each environment contains 100 evaluation problems,
comprising 20 start--goal pairs for each of five tasks.
A proportional controller with gain 5 executes the
planned waypoints, with actions clipped to the permitted
range. Success is determined by the environment's
goal-reaching flag within 1,000 environment steps.
All three EMS results use training seed 0 and planner
seed 0, with one rollout per problem. These are
single-seed success rates. The reported baseline results
are five-seed means.

\paragraph{Model and Training.}
EMS uses a CompDiffuser-style one-dimensional U-Net
with channel widths $(128,256,512,1024)$, GroupNorm,
and Mish activations. Residual blocks use kernel-five
convolutions. Separate convolutional encoders map the
left and right overlaps to 256-dimensional embeddings.
Two 32-dimensional binary tokens indicate whether the
segment's start or goal is pinned. Diffusion-time
conditioning is removed from both the trajectory
network and overlap encoders. The segment energy is
half the squared norm of the network output.

We train a separate model for each maze using EqM with
target scale $\lambda=8$ and linear target decay
$c(\gamma)=(1-\gamma)$. Contrastive supervision is
disabled ($\beta=0$). Training uses Adam with a constant
learning rate of $2\times10^{-4}$, batch size 128,
and no weight decay or dropout. EMA weights are
updated every ten optimizer updates, copying the
current weights during the first 2,000 updates and
subsequently using decay $0.995$. Evaluation uses
the EMA weights.

The planned training budgets were two million updates
for Medium and Large and 1.2 million for Giant.
We stopped training when continued training appeared
to provide little further improvement, rather than
using a predefined early-stopping criterion.
The final checkpoints contain 1,132,000 updates for
Medium, 1,028,000 for Large, and 1,004,000 for Giant.
All inference comparisons within each maze use its
same frozen checkpoint.

\paragraph{Endpoint and Overlap Conditioning.}
For each training segment, we independently choose a
conditioning mode at each end: pin the endpoint with
probability 0.4, supply overlap context with probability
0.4, or omit both with probability 0.2. Pinned endpoints
are replaced by their clean coordinates and assigned
zero weight in the gradient-matching loss. The loss is
averaged over the full tensor size, including the
masked coordinates.

Overlap context comes from the corresponding end of
the clean training segment. We corrupt this context
using the segment's interpolation coefficient but
independent Gaussian noise. The segment and its context
therefore have the same corruption level while their
overlapping coordinates can disagree. This exposes the
model to imperfect neighboring context during training.

\paragraph{Segment Refinement and Selection.}
Each planning call initializes 40 candidate plans from
independent Gaussian noise. We use three segments for
Medium, six for Large, and eight for Giant, following
the released CompDiffuser configurations. With
160-waypoint segments and 56-waypoint overlaps,
these produce initial trajectories of 368, 680,
and 888 waypoints, respectively.

All three main configurations use 50 GD sweeps with
step size $0.01$. Each sweep visits segments from start
to goal. A segment receives the updated overlap of its
left neighbor and the current overlap of its right
neighbor. These neighboring coordinates are held fixed
when computing the current segment's gradient and
refreshed before the next segment update. The outer
start and goal are pinned, and normalized coordinates
are clipped to $[-1,1]$ after each update. Refinement
does not inject additional noise.

After refinement, candidates are converted to world
coordinates. We score each candidate by summing the
mean squared discrepancies between adjacent overlaps,
select the candidate with the smallest mismatch,
and merge its segments using CompDiffuser's
exponential blending weights. Selection uses overlap
agreement rather than summed energy and does not
explicitly check for wall collisions.

Medium and Large execute the initial plan without
replanning. Giant permits up to ten replans when the
agent deviates from its target waypoint or the current
plan exceeds its tracking allowance. Each replan
generates 40 new candidates, with the segment count
adjusted according to the remaining planning horizon.

\paragraph{Overlap Guidance.}
Guidance combines the energy conditioned on neighboring
overlaps, $E_{\mathrm{cond}}$, with an energy evaluated
without overlap context, $E_{\mathrm{drop}}$:
\begin{equation}
    E_w
    =
    E_{\mathrm{drop}}
    +
    w\bigl(E_{\mathrm{cond}}-E_{\mathrm{drop}}\bigr).
\end{equation}
Both branches retain the same pinned endpoints and
endpoint tokens. At $w=1$, refinement uses only the
conditional energy. At $w=0.5$, it averages the
conditional and dropped-context energies.

We use guidance 1 for Medium and Giant and 0.5 for
Large, rather than CompDiffuser's shared guidance
setting. Partial guidance improves Large-maze success
relative to using the conditional energy alone.
It may reduce the influence of inconsistent neighboring
segments while preserving some coordination, although
our experiments do not isolate this mechanism.

\paragraph{Quantitative Results.}
EMS solves 100, 70, and 8 of the 100 evaluation problems
on Medium, Large, and Giant, respectively, compared
with CompDiffuser's reported success rates of
100\%, 100\%, and 68\%
(Table~\ref{tab:trajectory-stitching}).
Medium matches the reported baseline with half as many
model forward evaluations per initial planning call.
Large uses the same forward-evaluation budget as the
released baseline but achieves lower success.
Giant remains difficult despite allowing replanning.

\paragraph{Inference Ablations.}
The completed Large ablations use the checkpoint at
update 1,028,000, planner seed 0, the same 100 problems,
40 candidates, and no replanning. Unless varied,
inference uses six segments, 50 GD sweeps, step size
$0.01$, and guidance 0.5.

With guidance fixed to 1, step sizes $0.001$, $0.01$,
and $0.1$ achieve 24\%, 46\%, and 38\% success,
respectively. At step size $0.01$, guidance values
$0$, $0.25$, $0.5$, $1$, and $1.5$ achieve
60\%, 56\%, 70\%, 46\%, and 41\%.
Stronger overlap guidance therefore does not
consistently improve success.

With guidance 0.5, four and six segments both achieve
70\% success, while eight segments achieve 62\%.
We retain six segments for the main comparison to
match the released CompDiffuser configuration.
Changing the segment count changes both the planning
horizon and the random draws used for initialization,
even with the same planner seed. The 12-segment run
was stopped before completion and has no final score.

Increasing refinement from 50 to 100 sweeps raises
Large-maze success from 70\% to 72\% while doubling
the forward-evaluation count. We retain 50 sweeps
for the main comparison because the additional
refinement provides only a small gain.

Limited exploratory changes on Giant did not yield
an improvement, but we did not conduct a systematic
ablation sweep for that environment. We therefore
report its final configuration and success rate
without drawing broader conclusions about optimal
Giant-maze settings. Inference settings were chosen
using the evaluated problems, rather than an
additional untouched test set.

\paragraph{Inference Budget.}
For $P$ candidates, $K$ sweeps, $S$ segments, and
$B$ evaluated guidance branches, the candidate-weighted
forward-evaluation count for one planning call is
\begin{equation}
    N_{\mathrm{total}} = P K S B.
\end{equation}
Guidance 1 evaluates only the conditional branch.
Other evaluated guidance settings compute both
branches, including guidance 0.

Medium therefore uses
$40\times50\times3=6{,}000$ evaluations per initial
planning call, compared with 12,000 for CompDiffuser's
two-branch configuration. Large uses
$40\times50\times6\times2=24{,}000$,
matching the released baseline. Giant uses
$40\times50\times8=16{,}000$ evaluations for its
initial plan, compared with 32,000 for the corresponding
two-branch configuration.

Overlap scoring and blending require no additional
model evaluations. These counts exclude controller
evaluations and subsequent replanning. In particular,
Giant's total episode budget depends on the number
of replans and the segment count used in each call.
The initial-plan reduction does not establish the
same reduction over complete episodes.
Full accounting appears in
Appendix~\ref{app:inference-budget}.

\paragraph{Future Work.}
Although the learned segment energy is time-independent,
its conditioning context changes as neighboring
segments are refined. Jointly optimizing a complete
trajectory through composed segment energies could
provide a more direct way to coordinate these updates.
Selection could also account for collisions and
controller feasibility: small overlap mismatch alone
does not ensure that a stitched trajectory avoids
walls or can be executed successfully.